\documentclass[letterpaper, 10 pt, journal, twoside]{IEEEtran}
\IEEEoverridecommandlockouts

\usepackage{graphics}
\usepackage{epsfig}
\usepackage{amsmath}
\usepackage{amssymb}
\usepackage{hyperref}
\usepackage{xcolor}
\usepackage{tikz}
\usetikzlibrary{calc,arrows}
\usepackage{pgfplots}
\usepackage{siunitx}
\usepackage{adjustbox}
\usepackage{bm}
\usepackage{soul}
\usepackage[ruled,vlined,linesnumbered]{algorithm2e}
\usepackage{multirow}
\usepackage{booktabs}
\usepackage[caption=false,font=scriptsize]{subfig}
\usepackage{stfloats}
\pgfplotsset{compat=1.18}

\usepackage{etoolbox}
\usepackage{capt-of}

\usepackage{tabularx}
\usepackage{array}
\usepackage{booktabs}

\newcolumntype{Y}{>{\raggedright\arraybackslash}X}

\newcommand{\veca}{\mathbf{d}}
\newcommand{\vecp}{\mathbf{p}}
\newcommand{\vecq}{\mathbf{q}}
\newcommand{\vecr}{\mathbf{r}}
\newcommand{\vecv}{\mathbf{v}}
\newcommand{\vecb}{\mathbf{b}}
\newcommand{\vecf}{\mathbf{f}}

\newcommand{\matA}{\mathbf{A}}
\newcommand{\matM}{\mathbf{M}}
\newcommand{\matB}{\mathbf{B}}
\newcommand{\matJ}{\mathbf{J}}
\newcommand{\matR}{\mathbf{R}}
\newcommand{\matI}{\mathbf{I}}
\newcommand{\veczero}{\mathbf{0}}
\newcommand{\vecomega}{\bm{\omega}}
\newcommand{\vectau}{\bm{\tau}}
\newcommand{\veclambda}{\bm{\lambda}}

\newcommand{\vecupsilon}{\bm{\upsilon}}
\newcommand{\matW}{\mathbf{W}}

\newcommand\scalemath[2]{\scalebox{#1}{\mbox{\ensuremath{\displaystyle #2}}}}
\newcommand{\worldfsmall}{\scalemath{0.75}{\mathcal{W}}}
\newcommand{\bodyfsmall}{\scalemath{0.75}{\mathcal{B}}}
\newcommand{\vectbasisw}{\mathbf{e}^{\worldfsmall}}

\newcommand{\vectbasisb}{\mathbf{e}^{\bodyfsmall}}
\newcommand{\worldf}{\mathcal{W}}
\newcommand{\bodyf}{\mathcal{B}}
\newcommand{\configspace}{\mathcal{Q}}

\newcommand{\reals}{\mathbb{R}}
\newcommand{\realnum}[1]{\reals^{#1}}

\newcommand{\SEthree}{\mathrm{SE}(3)}
\newcommand{\SOthree}{\mathrm{SO}(3)}
\newcommand{\se}{\mathfrak{se}(3)}
\newcommand{\genconfig}{\vecq}
\newcommand{\genvel}{\vecupsilon}
\newcommand{\freegenvel}{\genvel_{\mathrm{free}}}
\newcommand{\robotpos}{\vecp_Q}
\newcommand{\loadpos}{\vecp_L}
\newcommand{\robotquat}{\vecr_Q}
\newcommand{\robotrot}{\matR(\robotquat)}
\newcommand{\robotvel}{\vecv_Q}
\newcommand{\loadvel}{\vecv_L}
\newcommand{\robotangvel}{\vecomega_Q}
\newcommand{\robotmass}{m_Q}
\newcommand{\loadmass}{m_L}
\newcommand{\robotinertia}{\matJ_Q}

\newcommand{\biasvec}{\vecb}
\newcommand{\inputmap}{\matB}
\newcommand{\actforce}{\vecf_a}
\newcommand{\actimpulse}{\veclambda_a}
\newcommand{\cablelength}{\ell}
\newcommand{\cablegap}{\Phi}
\newcommand{\cablejac}{\matJ_t}
\newcommand{\cablesigma}{\sigma_t}
\newcommand{\tension}{f_t}
\newcommand{\cableimpulse}{\lambda_t}
\newcommand{\lagmult}{\lambda^{*}}
\newcommand{\cableslack}{s}
\newcommand{\timestep}{h}
\newcommand{\thrust}{T}
\newcommand{\freecableoffset}{a_t}
\newcommand{\cablemobility}{c_t}
\newcommand{\barrierparam}{\mu}
\newcommand{\lagrangian}{\mathcal{L}}

\newcommand{\cabledirection}{\mathbf{n}}
\newcommand{\attachmentoffset}{\veca_Q}

\newcommand{\payloaddrag}{\mathbf{D}_L}

\title{\LARGE \bf
TI-MPC: Tension-Implicit Model Predictive Control for Agile Aerial Transportation Across Slack–Taut Transitions
}
\vspace{-15pt}

\author{Luis F. Recalde, Anirudh Nallawar and Guanrui Li
\thanks{This work has been submitted to the IEEE for
possible publication. Copyright may be transferred
without notice, after which this version may no
longer be accessible.}
\thanks{
The authors are with the Department of Robotics Engineering, Worcester Polytechnic Institute, Worcester, MA 01609, USA. {\tt\footnotesize email: \{lfrecalde, arnallawar, gli7\}@wpi.edu}.}
}

\begin{document}
\IEEEaftertitletext{%
    \begin{minipage}{\textwidth}
        \centering
        \includegraphics[width=\textwidth]
        {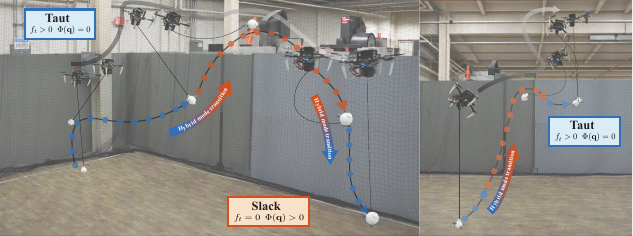}
        \captionof{figure}{
        Real-world trajectory tracking (left) and payload
position regulation (right) through slack--taut transitions
using our \textbf{TI-MPC}. Dotted arrows indicate the predicted
payload motion, with blue and orange denoting taut and
slack phases, respectively. The signed cable gap distinguishes the two modes:
$\cablegap(\genconfig)>0$ corresponds to a slack cable
with zero tension, $\tension=0$, whereas
$\cablegap(\genconfig)=0$ corresponds to a taut cable
with nonnegative tension, $\tension\geq0$.
 Our \textbf{TI-MPC} computes the cable impulse from the candidate
states and control inputs during optimization through
its differentiable tension-implicit model. This couples
future cable modes to the optimized control sequence
while tracking the reference trajectory or regulating
the payload to its desired equilibrium.
        }
        \label{fig:cover_image}
    \end{minipage}
    \vspace{0.5em}
     \vspace{-5pt}
}
\maketitle
\begin{abstract}
Quadrotors with cable-suspended payloads are a mechanically
simple platform for aerial transportation, and time-critical
delivery requires them to carry payloads at high speed.
Because a cable can only pull, agile maneuvers can drive its
tension to zero, and the payload then moves ballistically
on a slack cable. When the cable becomes taut again, a
tension impulse abruptly changes the quadrotor and payload
velocities, and its magnitude can grow with payload mass.
Feedback cannot reduce this impulse once it occurs, so a
controller must predict slack--taut transitions within its
horizon and plan control inputs that account for them.
Several existing hybrid MPC formulations either retain
the detected cable mode throughout the prediction horizon
or forecast a cable-mode sequence using nominal control
inputs. The former cannot anticipate future transitions,
whereas the latter may prescribe a mode sequence that
becomes inconsistent with the optimized state and control
trajectories.
We introduce Tension-Implicit Model Predictive Control
(TI-MPC), which relaxes cable complementarity constraints
to obtain closed-form, differentiable dynamics and cable
impulses evaluated from candidate states and control inputs
during optimization. We solve the resulting problem using
control-limited feasibility-driven differential dynamic
programming (Box-FDDP).
In the real-world experiments, TI-MPC reduces mean payload
settling time by $27.1\%$ relative to HPA-MPC.
For a reference trajectory with a maximum desired payload
speed of $4.41$\,m/s, TI-MPC reduces mean payload position
RMSE by $39.1\%$ relative to HPA-MPC.
TI-MPC also completes all five hardware trials of the
$5.74$\,m/s reference, whereas HPA-MPC completes none.
Our hardware evaluation also extends to heavier payloads,
demonstrating agile transportation through slack--taut
transitions with payload masses up to $0.415$\,kg,
maximum payload speeds of $5.5$\,m/s, and estimated
peak cable tensions near $80$\,N.
\end{abstract}

\section{Introduction}
\label{sec:introduction}

Micro aerial vehicles (MAVs), particularly quadrotors with
cable-suspended payloads, provide a mechanically simple platform for
aerial transportation, including package delivery and aerial
manipulation~\cite{guo2020delivery,Li2025}. Time-critical
applications, such as search and rescue~\cite{Bernard2011},
motivate rapid transportation through constrained
environments~\cite{Sarvaiya2026}.
Allowing the cable to become slack can facilitate passage
through narrow openings by temporarily reducing the
quadrotor--payload separation~\cite{zeng2020flatness,wang2024impactor}.
Cable-mode transitions can also arise from external disturbances
or physical interaction~\cite{sarvaiya2025hpa,recalde2026eshpc}.
These transitions change the dynamic coupling and control
authority over the payload: tension transmits forces in the
taut mode, whereas the payload evolves without cable actuation
in the slack mode. Slack-to-taut transitions can generate cable impulses
that cause abrupt velocity changes, complicating
high-speed transportation with substantial payload masses.
This motivates control strategies that implicitly account
for the influence of control inputs on cable modes and the
coupled quadrotor--payload dynamics.

Existing methods for cable-suspended aerial transportation
differ in their treatment of cable dynamics.
Taut-cable formulations enable agile transportation while
maintaining cable tension~\cite{Jimnez-Cano2022,Sun2025,Wang2026}.
Hybrid trajectory optimization accounts for cable
modes~\cite{tang2015miqp,foehn2017fast,zeng2020flatness},
while hybrid MPC incorporates mode-dependent dynamics
and cost functions~\cite{sarvaiya2025hpa,recalde2026eshpc,wang2024impactor}.
HPA-MPC selects its dynamics and costs according to the
detected cable mode and holds this mode fixed throughout
the prediction horizon~\cite{sarvaiya2025hpa}.
ES-HPC-MPC incorporates mode-dependent stability and
perception constraints~\cite{recalde2026eshpc}.
IMPACTOR instead predicts a cable-mode sequence under
nominal control inputs and incorporates it into the MPC
prediction model~\cite{wang2024impactor}.
If this sequence remains fixed during optimization,
deviations from the nominal inputs may produce state
trajectories inconsistent with the prescribed modes.
Such inconsistencies can degrade tracking performance and
disturbance rejection when aggressive maneuvers or external
disturbances modify the timing of slack--taut transitions.

Contact-implicit control couples interaction impulses to
predicted states and control inputs, allowing future mode
transitions to change during optimization without a
prescribed sequence~\cite{lecleach2024fast}.
This approach is relevant to cable-suspended transportation,
where control inputs influence both cable modes and
quadrotor--payload dynamics.
Cui et al.~\cite{cui2026implicit} incorporate cable tension
and ground contact into a control framework
with a one-step prediction horizon.
Extending such formulations to real-time MPC over a
multi-step horizon requires efficient evaluation and
differentiation of the system dynamics.
Efficient computation of the discrete-time model and its
state and input sensitivities is therefore essential.

In this work, we propose \textbf{Tension-Implicit Model
Predictive Control (TI-MPC)} for agile aerial
transportation with a cable-suspended payload through
slack--taut transitions (see Fig.~\ref{fig:cover_image}).
We relax the cable complementarity condition to derive
closed-form, differentiable expressions for the cable
impulse and discrete-time dynamics. The resulting smooth prediction model evaluates
the cable impulse from the candidate states and control inputs
at each prediction stage. Consequently, predicted cable modes
can evolve during optimization without an externally prescribed
cable-mode sequence. We embed this model in a nonlinear MPC
formulation solved using control-limited feasibility-driven
differential dynamic programming
(Box-FDDP)~\cite{Mastalli2022} to compute control sequences
that account for planned and induced
slack--taut transitions.
The main contributions are as follows:

\begin{itemize}
    \item We derive a differentiable prediction model for the
quadrotor--payload system with closed-form expressions
for the cable impulse and discrete-time dynamics.
The model provides a smooth approximation of slack--taut
transitions without external mode scheduling.

    \item We develop a real-time MPC controller using
    Box-FDDP that couples predicted cable transitions with
    the optimized state and control trajectories, while
    minimizing quadrotor and payload tracking costs.
    \item We evaluate \textbf{TI-MPC} against HPA-MPC and
 FLARE policy in simulation, and against HPA-MPC
in real-world experiments, quantifying regulation performance and
trajectory-tracking accuracy through slack--taut
transitions.
To the best of our knowledge, \textbf{TI-MPC} provides the first hardware demonstration of agile transportation through slack--taut transitions with a $0.415\,\mathrm{kg}$
payload, speeds up to $5.5\,\mathrm{m/s}$, and estimated cable tension reaching approximately $80\,\mathrm{N}$ at cable engagement.
 \vspace{-5pt}
\end{itemize}

\section{Related Work}
\label{sec:related_works}
Early studies established hybrid modeling and control
of quadrotors with cable-suspended payloads.
Sreenath et al.~\cite{sreenath2013hybrid} developed a
differentially flat hybrid model and geometric tracking
controllers. Tang and Kumar~\cite{tang2015miqp} formulated
hybrid trajectory generation as a mixed-integer quadratic
program and demonstrated payload transport, pickup, and
release in hardware. Cruz and Fierro~\cite{cruz2017lifting}
developed a model and tracking controller for load
lifting through setup, pull, and raise modes.

Complementarity constraints represent cable-mode transitions
within trajectory optimization without prescribing a mode
sequence. Foehn et al.~\cite{foehn2017fast} modeled the payload
using passive revolute and prismatic joints and formulated
a complementarity-constrained trajectory optimization problem.
However, they reported only optimized trajectories with
a taut cable, including the pre-release phase of the
throwing maneuver.
Zeng et al.~\cite{zeng2020flatness} combined differential
flatness, direct collocation, and complementarity constraints
to generate hybrid motions. Their taut--slack--taut
window-passage maneuver was demonstrated only in simulation,
whereas hardware experiments focused on obstacle avoidance
and waypoint navigation.
Solving these complementarity-constrained problems can be
computationally demanding in real-time receding-horizon control,
motivating prediction models that support efficient online
evaluation and differentiation of the hybrid dynamics.

Hybrid MPC methods differ in how they represent future
cable modes. HPA-MPC~\cite{sarvaiya2025hpa} selects its
dynamics and costs according to the detected mode and
holds this mode fixed throughout the prediction horizon.
ES-HPC-MPC~\cite{recalde2026eshpc} incorporates exponential
stability and perception constraints into a mode-dependent
formulation and demonstrates recovery from induced
slack--taut transitions in hardware.
IMPACTOR~\cite{wang2024impactor} combines polynomial
trajectory optimization with hybrid MPC and demonstrates
cable-mode transitions in real-world experiments.
Its controller forecasts a cable-mode sequence under
nominal inputs for use in the prediction model.
If this sequence remains fixed during optimization,
deviations from the nominal inputs may produce state
trajectories inconsistent with the prescribed modes.
This motivates updating the predicted cable modes together
with the candidate state and control trajectories during
optimization.

Learning-based control provides an alternative to online
trajectory optimization for agile suspended-payload flight.
FLARE~\cite{Cao2026} learns policies for payload regulation
and gate traversal, while ASTER~\cite{Cao2026ASTER} extends
learned control to inverted flight.
These policies accommodate cable-mode transitions without
explicitly optimizing a mode sequence online.
FLARE demonstrates payload targeting with a $70\,\mathrm{g}$
load and a peak payload speed of $3.74\,\mathrm{m/s}$,
whereas ASTER performs double-loop maneuvers with a
$35\,\mathrm{g}$ load and a maximum quadrotor speed of
$6.63\,\mathrm{m/s}$.
Among model-based approaches, HPA-MPC reports a maximum
payload speed of $4.2\,\mathrm{m/s}$ with a
$100\,\mathrm{g}$ load during Lissajous
tracking~\cite{sarvaiya2025hpa}.
Cooperative transportation supports larger payloads:
Sun et al.~\cite{Sun2025} use three quadrotors to transport
a $1.4\,\mathrm{kg}$ load along a reference trajectory
with a maximum velocity of $5\,\mathrm{m/s}$ while maintaining
taut cables. These results motivate investigating agile
transportation through slack--taut transitions with
substantial payload masses using a single quadrotor.

Contact-implicit optimization incorporates hybrid
interactions into trajectory optimization and predictive
control. Howell et al.~\cite{howell2022optimization}
formulate constrained dynamics as a lower-level optimization
problem and differentiate its solution for trajectory
optimization.
In aerial transportation, Cui et al.~\cite{cui2026implicit}
incorporate cable tension and ground contact into
a control framework for
cooperative transportation. Their controller uses a one-step prediction horizon and a primal--dual
interior-point method.
Extending these models to real-time NMPC requires efficient
dynamics evaluation and differentiation over a multi-step
prediction horizon.

Our \textbf{TI-MPC} addresses this requirement through a
closed-form, differentiable cable impulse model embedded
in finite-horizon MPC. The impulse is evaluated directly from the candidate
states and control inputs. Consequently, predicted cable modes evolve
with the optimized trajectory without an externally
prescribed mode sequence.
We evaluate \textbf{TI-MPC} in simulation and hardware
experiments involving planned and induced slack--taut
transitions, with payload masses up to $0.415\,\mathrm{kg}$
and maximum payload speeds of
$5.5\,\mathrm{m/s}$.
\vspace{-5pt}
\section{Hybrid System Dynamics}
In this section, we formulate the dynamics of a quadrotor transporting
a cable-suspended payload. The system exhibits hybrid behavior due
to transitions between taut and slack cable modes. We capture the
hybrid nature of the cable dynamics through the Signorini condition \cite{JustinCarpentier},
expressed as a complementarity constraint. We then derive a
discrete-time model of the coupled dynamics through a
velocity-projection problem formulated as a quadratic program (QP).
Relaxing the associated complementarity condition yields
a closed-form, differentiable transition map, as derived in
Section~\ref{Single Quadrotor with a Cable-Suspended Payload}.
The resulting model is used in our \textbf{TI-MPC}
framework presented in Section~IV.

Throughout this work, scalars are denoted by nonbold symbols,
such as $a \in \reals$, while bold lowercase and uppercase symbols
denote vectors $\veca \in \realnum{n}$ and matrices
$\matA \in \realnum{n \times m}$, respectively.
The vertical concatenation of $p$ vectors
$\veca_i \in \realnum{n_i}$ is written as
$
\veca =
\begin{bmatrix}
    \veca_1^{\top} & \cdots & \veca_p^{\top}
\end{bmatrix}^{\top}
$.

The operators $\operatorname{diag}(a_1,\ldots,a_n)$ and
$\operatorname{blkdiag}(\matA_1,\ldots,\matA_p)$ construct diagonal
and block-diagonal matrices from scalar entries and matrix blocks,
respectively. The identity and zero matrices are denoted by
$\mathbf{I}_{n \times n} \in \realnum{n \times n}$ and
$\mathbf{0}_{n \times m} \in \realnum{n \times m}$, respectively.
The Euclidean and weighted norms of a vector $\veca$ are defined as
$
\|\veca\|_2 = \sqrt{\veca^{\top}\veca}
$
and
$
\|\veca\|_{\matW} = \sqrt{\veca^{\top}\matW\veca},
$
where $\matW \in \realnum{n \times n}$ is symmetric positive
definite, with $\matW \succ 0$.

\begin{figure}[t]
    \centering
    \includegraphics[width= 0.8\columnwidth]{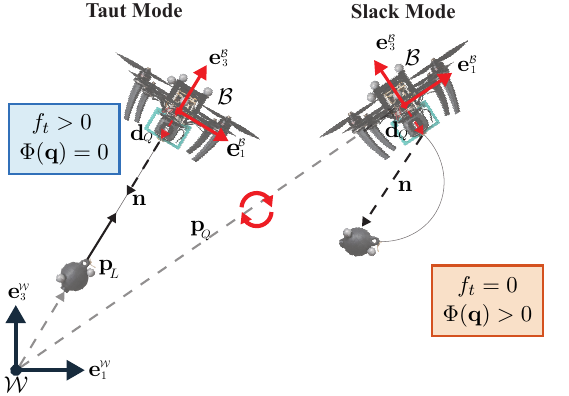} 
    \caption{System representation of a quadrotor with a cable-suspended payload during slack--taut transitions.\label{fig:Quadrotor_with_cable-suspended_load}}
     \vspace{-15pt}
\end{figure}

Coordinate frames are specified by their orthonormal basis vectors.
The world frame is denoted by
$
\worldf =
\lbrace
    \vectbasisw_1,
    \vectbasisw_2,
    \vectbasisw_3
\rbrace.
$
Rotations between coordinate frames are represented by unit
quaternions $\mathbf{r} \in \mathbb{S}^{3}$.
The quaternion-to-rotation mapping
$
\mathbf{R}:
\mathbb{S}^{3}
\rightarrow
\mathrm{SO}(3)
\subset
\realnum{3 \times 3}
$
maps the unit quaternion to its corresponding rotation matrix.
The relevant system variables are summarized in
Table~\ref{tab:single_quadrotor}, and the system representation is
illustrated in Fig.~\ref{fig:Quadrotor_with_cable-suspended_load}.
We formulate the dynamics of the system 
under the following assumptions:
\begin{itemize}
    \item The cable is modeled as a massless and inextensible element that transmits only tension.
    \item Aerodynamic ground effects are assumed to be negligible.
    \item The cable attachment point is located at a fixed
    offset from the quadrotor's center of mass (CoM), which is assumed to coincide with its geometric center.
   \item The payload is modeled as a point mass subject to linear aerodynamic drag, while aerodynamic drag on the quadrotor is neglected.
\end{itemize}

\subsection{Quadrotor with a Cable-Suspended Payload}
\label{Single Quadrotor with a Cable-Suspended Payload}
\subsubsection{Continuous-Time Dynamics}
We consider a quadrotor transporting a point-mass payload
suspended by a massless, inextensible cable of length
$\cablelength>0$. The cable attachment point is located
at a fixed offset from the quadrotor's center of mass,
specified by the body-frame vector $\attachmentoffset$.
We describe the system configuration on the manifold
$\configspace\cong\SEthree\times\realnum{3}$ and write it as
\[
\genconfig
=
\left(
    \robotpos,\,
    \robotrot,\,
    \loadpos
\right)
\in\configspace,
\]
where $\robotpos$ and $\loadpos$ denote the quadrotor and payload
positions, respectively, expressed in $\worldf$. The rotation matrix
$\robotrot\in\SOthree$ represents the quadrotor attitude and maps
vectors from the body-fixed frame $\bodyf$ to the world frame $\worldf$.

The tangent space $T_{\genconfig}\configspace$ is identified with
$\se\times\realnum{3}$ through a mixed-frame representation. The
corresponding generalized velocity coordinates are
\[
\genvel
=
\begin{bmatrix}
    \robotvel^\top &
    \robotangvel^\top &
    \loadvel^\top
\end{bmatrix}^{\top}
\in\realnum{9},
\]
where the linear velocities $\robotvel$ and $\loadvel$ are expressed
in $\worldf$, while the angular velocity $\robotangvel$ is expressed
in $\bodyf$.

The cable imposes a unilateral distance constraint described by
the signed gap function
\begin{equation}
\cablegap(\genconfig)
:=
\cablelength
-
\left\|\loadpos-\robotpos - \robotrot \attachmentoffset \right  \|_2
\geq0.
\label{eq:cable_gap}
\end{equation}
A positive gap $\cablegap(\genconfig) > 0$ corresponds to a slack cable, whereas a zero gap $\cablegap(\genconfig) = 0$
corresponds to a taut cable. We assume that the payload and its attachment point on
the quadrotor never coincide, i.e.,
$\left\|\loadpos-\robotpos-\robotrot\attachmentoffset\right\|_2>0$,
so that the derivatives of the gap function are well defined.

Following a constrained rigid-body formulation
\cite{QuentinLeLidec}, the coupled dynamics are written as
\begin{equation}
\matM\dot{\genvel}
+
\biasvec(\genvel)
=
\inputmap(\genconfig)\actforce
+
\cablejac(\genconfig)^\top\tension,
\label{eq:coupled_dynamics}
\end{equation}
where
\[
\matM
=
\operatorname{blkdiag}
\left(
    \robotmass\matI_3,\,
    \robotinertia,\,
    \loadmass\matI_3
\right),
\]
\[
\biasvec(\genvel)
=
\begin{bmatrix}
    \robotmass g\vectbasisw_3\\
    \robotangvel\times
    \left(\robotinertia\robotangvel\right)\\
    \loadmass g\vectbasisw_3 + \payloaddrag\loadvel
\end{bmatrix},
\inputmap(\genconfig)
=
\begin{bmatrix}
    \robotrot\vectbasisw_3 & \mathbf{0}_{3\times3}\\
    \mathbf{0}_{3\times1} & \matI_3\\
    \mathbf{0}_{3\times1} & \mathbf{0}_{3\times3}
\end{bmatrix}.
\]
Here, $\robotmass,\loadmass>0$ are the quadrotor and payload masses,
$\robotinertia=\operatorname{diag}(J_{xx},J_{yy},J_{zz})\succ0$
is the quadrotor inertia matrix expressed in $\bodyf$, and
$g=9.81\,\mathrm{m/s^2}$ is the gravitational acceleration.
The vector $\vectbasisw_3$ points upward and the quadrotor thrust acts
along the body axis $\vectbasisb_3 =  \robotrot\vectbasisw_3$.
\begin{table}[t]
    \caption{Quadrotor with Cable-Suspended Payload Nomenclature}
    \label{tab:single_quadrotor}
    \renewcommand{\arraystretch}{1.2}
    \begin{tabularx}{\columnwidth}{
        @{}
        >{\centering\arraybackslash}p{0.33\columnwidth}
        Y
        @{}
    }
        \toprule
        \textbf{System Variables}
        &
        \textbf{Description}
        \\
        \midrule
        $\bodyf=  \lbrace
        \vectbasisb_1,
        \vectbasisb_2,
        \vectbasisb_3
        \rbrace$
        &
        Body frame located at the quadrotor CoM.
        \\
        $\loadpos,\robotpos\in\realnum{3}$
        &
        Payload and quadrotor positions  in $\worldf$.
        \\
        $\attachmentoffset\in\realnum{3}$
        &
        Offset vector from the quadrotor's CoM to the cable
attachment point, expressed in $\bodyf$.
        \\
        $\payloaddrag\in\realnum{3\times3}$
        &
        Payload drag matrix in $\worldf$.
        \\
        $\robotrot\in\SOthree$
        &
        Rotation matrix of the quadrotor.
        \\
        $\loadvel,\robotvel\in\realnum{3}$
        &
        Payload and quadrotor linear velocities, expressed in
        $\worldf$.
        \\
        $\robotangvel\in\realnum{3}$
        &
        Quadrotor angular velocity, expressed in $\bodyf$.
        \\
        $\genconfig\in\configspace$
        &
        System configuration.
        \\
        $\genvel\in\realnum{9}$
        &
        Mixed-frame generalized velocity.
        \\
        $\matM\in\realnum{9\times9}$
        &
        Generalized mass matrix.
        \\
        $\robotinertia\in\realnum{3\times3}$
        &
        Quadrotor inertia matrix, expressed in $\bodyf$.
        \\
        $\biasvec(\genvel)\in\realnum{9}$
        &
        Gravity, gyroscopic terms, and payload drag.
        \\
        $\inputmap(\genconfig)\in\realnum{9\times4}$
        &
        Map from control inputs to generalized forces.
        \\
        $\actforce\in\realnum{4}$
        &
        Collective thrust and body torque.
        \\
        $\tension\geq0$
        &
        Cable tension.
        \\
    $\cablejac(\genconfig)\in\realnum{1\times9}$
        &
        Cable-gap Jacobian.
        \\
        $\actimpulse\in\realnum{4}$
        &
        Actuation impulse.
        \\
        $\cableimpulse\geq0$
        &
        Cable impulse.
        \\
        $\freegenvel\in\realnum{9}$
        &
        Generalized velocity without the cable impulse.
        \\
        $\cablelength>0$
        &
        Cable length.
        \\
        $\cablegap(\genconfig)\in\reals$
        &
        Signed cable gap.
        \\
$\cablesigma(\genvel^{+},\genconfig)\in\reals$
        &
        Affine next-step cable gap constraint divided
        by $\timestep$.
        \\
        $\timestep>0$
        &
        Integration step.
        \\
        \bottomrule
    \end{tabularx}
    \vspace{-15pt}
\end{table}
The bias vector $\biasvec(\genvel)$ contains the gravitational
forces, the gyroscopic term associated with the quadrotor
rotational dynamics, and the payload drag term. The control input is
\[
\actforce
=
\begin{bmatrix}
    \thrust & \vectau^\top
\end{bmatrix}^{\top}
\in\realnum{4},
\]
where $\thrust$ is the thrust and $\vectau$ is the body
torque expressed in $\bodyf$. The matrix $\inputmap(\genconfig)$
maps these inputs into generalized forces.

$\tension$ denotes the cable tension, and
\[\begin{aligned}\frac{\partial \cablegap (\genconfig)}{\partial (\genconfig)} & = \cablejac(\genconfig) \\ & = \begin{bmatrix}
   \cabledirection^{\top} &  \left[\attachmentoffset \times
\left(\robotrot^\top \cabledirection\right)\right]^\top & -\cabledirection^{\top}
\end{bmatrix}\\
\end{aligned}\]
is the Jacobian of the cable gap and 
\[\begin{aligned}
\cabledirection & = \frac{\loadpos-\robotpos - \robotrot \attachmentoffset}{\left\|\loadpos-\robotpos - \robotrot \attachmentoffset\right\|_{2}} 
\end{aligned}\] is the unit vector pointing from the cable attachment point on the quadrotor to the payload. 
The transpose of the cable-gap Jacobian maps the cable tension to the corresponding force and moment acting on the quadrotor and force acting on the payload.

The unilateral cable constraint and its associated tension satisfy
the Signorini condition \cite{JustinCarpentier},
\begin{equation}
0
\leq
\tension
\ \perp\
\cablegap(\genconfig)
\geq
0,
\label{eq:cable_complementarity}
\end{equation}
where $\perp$ denotes complementarity. Equivalently,
$\tension\geq0$, $\cablegap(\genconfig)\geq0$, and
$\tension\cablegap(\genconfig)=0$. Thus, a slack cable
$\cablegap(\genconfig)>0$ transmits no tension $\tension=0$, whereas positive
tension $\tension > 0$ requires a zero gap $\cablegap(\genconfig)=0$. An illustration of this behavior is presented in Fig.~\ref{fig:Quadrotor_with_cable-suspended_load}.
To capture the velocity evolution associated with transitions between slack and taut cable modes, we formulate the coupled dynamics in \eqref{eq:coupled_dynamics}  using an impulse-based discrete-time model.


\subsubsection{Impulse-Based Dynamics}

Considering that the control input remains constant over an integration interval,
the dynamics in~\eqref{eq:coupled_dynamics} are approximated using
a semi-implicit Euler scheme:
\begin{subequations}
\begin{align}
\genvel^{+}
&=
\genvel
+
\timestep\matM^{-1}
\left(
    \inputmap(\genconfig)\actforce
    +
    \cablejac(\genconfig)^\top\tension
    -
    \biasvec(\genvel)
\right),
\label{eq:coupled_dynamics_discrete_time}\\
\genconfig^{+}
&=
\genconfig\boxplus\timestep\genvel^{+}.
\label{eq:quad_free_velocity}
\end{align}
\end{subequations}
Here, $\timestep>0$ is the integration step, $\boxplus$ denotes a retraction on $\configspace$ 
and the superscript $+$ denotes the states at the next time step.

Introducing the actuation impulse
$\actimpulse=\timestep\actforce$ and the cable impulse
$\cableimpulse=\timestep\tension$, the velocity update becomes
\begin{subequations}
\label{eq:coupled_dynamics_impulse}
\begin{align}
\genvel^{+}
&=
\freegenvel
+
\matM^{-1}\cablejac(\genconfig)^\top\cableimpulse\label{eq:coupled_dynamics_impulse_a},\\
\freegenvel
&=
\genvel
+
\matM^{-1}
\left(
    \inputmap(\genconfig)\actimpulse
    -
    \timestep\biasvec(\genvel)
\right)\label{eq:coupled_dynamics_impulse_b}.
\end{align}
\end{subequations}
The free generalized velocity $\freegenvel$ includes the effects
of actuation, gravity, the gyroscopic term and drag, while excluding
the cable impulse. Here, $\cableimpulse/\timestep$ represents the cable
tension averaged over the time step, rather than
the instantaneous tension.

A first-order Taylor expansion of the signed cable gap
function in \eqref{eq:cable_gap} yields
\[
\cablegap(\genconfig^{+})
\approx
\cablegap(\genconfig)
+
\timestep\cablejac(\genconfig)\genvel^{+}.
\]
We therefore impose the discrete complementarity condition on
the corresponding affine approximation:
\begin{equation}
0
\leq
\cableimpulse
\ \perp\
\cablesigma(\genvel^{+},\genconfig)
\geq
0,
\label{eq:cable_complementarity_linearization}
\end{equation}
where
\[
\cablesigma(\genvel^{+},\genconfig)
=
\cablejac(\genconfig)\genvel^{+}
+
\frac{\cablegap(\genconfig)}{\timestep}
\]
approximates the next-step cable gap divided by the integration
step. This time-stepping formulation enforces the affine approximation of the unilateral cable constraint, $\cablesigma(\genvel^{+},\genconfig)\geq0$, but does not, in general, guarantee satisfaction of the nonlinear constraint $\cablegap(\genconfig^+)\geq0$ after configuration integration. This treatment follows established velocity-level formulations in contact simulation and contact-implicit control \cite{QuentinLeLidec, JustinCarpentier}. 

\subsubsection{Tension-Implicit Dynamics as an Optimization Problem}

For a fixed current state and control input, the impulse dynamics
in~\eqref{eq:coupled_dynamics_impulse} and the complementarity
condition in~\eqref{eq:cable_complementarity_linearization} are
equivalently characterized by the following quadratic program (QP):
\[
\begin{aligned}
\min_{\genvel^{+}}\quad
&
\frac{1}{2}
\left\|\genvel^{+}-\freegenvel\right\|_{\matM}^{2}
\\
\text{subject to}\quad
&
-\cablesigma(\genvel^{+},\genconfig)\leq0.
\end{aligned}
\]
Introducing a nonnegative slack variable $\cableslack \in \reals$ gives the
equivalent formulation
\begin{equation}
\begin{aligned}
\min_{\genvel^{+},\,\cableslack}\quad
&
\frac{1}{2}
\left\|\genvel^{+}-\freegenvel\right\|_{\matM}^{2}
\\
\text{subject to}\quad
&
\cableslack-\cablesigma(\genvel^{+},\genconfig)=0,
\\
&
\cableslack\geq0.
\end{aligned}
\label{eq:cable_projection_slack_equivalence}
\end{equation}
The objective penalizes deviations from the free generalized
velocity \eqref{eq:coupled_dynamics_impulse_b}, while the equality constraint identifies $\cableslack$
with the affine residual $\cablesigma(\genvel^{+},\genconfig)$.

To establish its equivalence with the impulse dynamics, we derive
the Karush--Kuhn--Tucker (KKT) conditions. The Lagrangian of
\eqref{eq:cable_projection_slack_equivalence} is
\begin{equation}
\begin{aligned}
\lagrangian
={}&
\frac{1}{2}
\left\|\genvel^{+}-\freegenvel\right\|_{\matM}^{2}
&+
\lagmult
\left(
    \cableslack-\cablesigma(\genvel^{+},\genconfig)
\right),
\end{aligned}
\label{eq:cable_projection_slack_equivalence_lagrange}
\end{equation}
where $\lagmult\in\reals$ is the multiplier associated with the
equality constraint. The KKT conditions become
\begin{subequations}
\begin{align}
\vecr_s
&=
\matM\left(\genvel^{+}-\freegenvel\right)
-
\cablejac(\genconfig)^\top\lagmult
=
\veczero,
\\
r_e
&=
\cableslack
-
\cablejac(\genconfig)\genvel^{+}
-
\frac{\cablegap(\genconfig)}{\timestep}
=
0,
\\
r_c
&=
\cableslack\lagmult
=
0,
\qquad
\cableslack,\lagmult\geq0.
\label{eq:complementarity_condition}
\end{align}
\end{subequations}
Here, $\vecr_s$, $r_e$, and $r_c$ denote the stationarity, equality,
and complementarity residuals, respectively. These conditions
are necessary and sufficient for optimality.

The stationarity equation recovers the impulse-based velocity
update presented in \eqref{eq:coupled_dynamics_impulse_a} and identifies the multiplier with the cable impulse,
$\lagmult=\cableimpulse$. The equality and complementarity
conditions recover the discrete complementarity condition \eqref{eq:cable_complementarity_linearization}.

Although the velocity and cable impulse are uniquely determined,
the solution map is generally only piecewise smooth. Its
derivatives can be discontinuous or undefined when the discrete
cable constraint becomes active or inactive, which complicates
the use of gradient-based trajectory optimization.

\subsubsection{Relaxed Tension-Implicit Dynamics}

To obtain a differentiable prediction model, we introduce a
log-barrier relaxation of the slack non-negativity constraint:
\begin{subequations}
\begin{align}
\min_{\genvel^{+},\,\cableslack>0}\quad
&
\frac{1}{2}
\left\|\genvel^{+}-\freegenvel\right\|_{\matM}^{2}
-
\barrierparam
\log\left(
    \cableslack
\right)
\label{eq:cable_projection_objective_slack}
\\
\text{subject to}\quad
&
\cableslack-\cablesigma(\genvel^{+},\genconfig)=0.
\label{eq:linearized_cable_constraint_barrier}
\end{align}
\end{subequations}
Here, $\barrierparam>0$ is a fixed barrier parameter.
The corresponding Lagrangian is
\begin{equation}
\begin{aligned}
\lagrangian_{\barrierparam}
={}&
\frac{1}{2}
\left\|\genvel^{+}-\freegenvel\right\|_{\matM}^{2}
&+
\lagmult
\left(
    \cableslack-\cablesigma(\genvel^{+},\genconfig)
\right)
&-
\barrierparam
\log\left(
    \cableslack
\right).
\end{aligned}
\label{eq:Lagrangian_barrier}
\end{equation}
The perturbed KKT
conditions therefore take the form
\begin{subequations}
\label{eq:complementarity_condition_barrier}
\begin{align}
\vecr_{\barrierparam,s}
&=
\matM\left(\genvel^{+}-\freegenvel\right)
-
\cablejac(\genconfig)^\top\lagmult
=
\veczero,
\label{eq:complementarity_condition_barrier_a}\\
r_{\barrierparam,e}
&=
\cableslack
-
\cablejac(\genconfig)\genvel^{+}
-
\frac{\cablegap(\genconfig)}{\timestep}
=
0,
\label{eq:complementarity_condition_barrier_b}\\
r_{\barrierparam,c}
&=
\cableslack\lagmult-\barrierparam
=
0,
\qquad
\cableslack,\lagmult>0\label{eq:complementarity_condition_barrier_c}.
\end{align}
\end{subequations}
The residuals
$\vecr_{\barrierparam,s}$,
$r_{\barrierparam,e}$, and
$r_{\barrierparam,c}$
represent stationarity, equality feasibility, and perturbed
complementarity, respectively.

For a fixed $\barrierparam>0$, this nonlinear system can be
solved using a primal-dual Newton method. Linearizing the
residuals gives
\begin{equation}
\begin{bmatrix}
    \matM
    &
    -\cablejac(\genconfig)^\top
    &
    \mathbf{0}_{9\times1}
    \\
    -\cablejac(\genconfig)
    &
    0
    &
    1
    \\
    \mathbf{0}_{1\times9}
    &
    \cableslack
    &
    \lagmult
\end{bmatrix}
\begin{bmatrix}
    \Delta\genvel^{+}\\
    \Delta\lagmult\\
    \Delta\cableslack
\end{bmatrix}
=
-
\begin{bmatrix}
    \vecr_{\barrierparam,s}\\
    r_{\barrierparam,e}\\
    r_{\barrierparam,c}
\end{bmatrix}.
\label{eq:barrier_solution_explicit_full}
\end{equation}
The Newton increment is applied with a step length that preserves
the strict positivity of $\cableslack$ and $\lagmult$ while
reducing the residual norm.

For the single quadrotor
transporting a point-mass payload, the same optimality
conditions admit a closed-form solution. Substituting the velocity update obtained from stationarity into
the equality constraint, we can define
\[
\freecableoffset
=
\cablejac(\genconfig)\freegenvel
+
\frac{\cablegap(\genconfig)}{\timestep},
\qquad
\cablemobility
=
\cablejac(\genconfig)\matM^{-1}
\cablejac(\genconfig)^\top
>
0.
\]
Therefore, the equality constraint yields
\[
\cableslack
=
\freecableoffset+\cablemobility\lagmult.
\]
Combining this expression with the perturbed complementarity condition and selecting the positive root, we obtain the cable impulse and slack:
\begin{subequations}
\label{eq:single_solution_tension}
\begin{align}
\lagmult
&=
\frac{
    -\freecableoffset
    +
    \sqrt{
        \freecableoffset^2
        +
        4\cablemobility\barrierparam
    }
}{
    2\cablemobility
},
\\
\cableslack
&=
\frac{
    \freecableoffset
    +
    \sqrt{
        \freecableoffset^2
        +
        4\cablemobility\barrierparam
    }
}{
    2
}.
\end{align}
\end{subequations}
Both variables are strictly positive for $\barrierparam>0$ and
satisfy the perturbed complementarity condition \eqref{eq:complementarity_condition_barrier_c}.
Thus, the cable impulse in the \textbf{TI-MPC} framework
is computed directly from the system state and control
inputs using \eqref{eq:single_solution_tension}.
 \vspace{-5pt}


\section{Tension-Implicit MPC}
\label{Tension-Implicit MPC}
In this section, we formulate \textbf{Tension-Implicit Model
Predictive Control (TI-MPC)} for a quadrotor transporting a
cable-suspended payload. We embed the closed-form,
differentiable dynamics in \eqref{eq:transition_map} into
a finite-horizon optimal control problem. The controller
minimizes quadrotor and payload tracking costs subject to
the discrete-time dynamics and actuator bounds.
At each prediction stage, the cable impulse is recomputed
as the candidate states and control inputs are updated
during optimization. This couples future cable interaction
to the optimized trajectory, allowing predicted slack--taut
transitions to evolve without a prescribed cable-mode sequence.
\vspace{-15pt}
\subsection{MPC Overview}
At each sampling instant, we solve the optimal control problem
over $N$ prediction intervals of duration $\timestep$ using
control-limited feasibility-driven differential dynamic programming
(Box-FDDP)~\cite{Mastalli2022}. The problem is formulated as
\begin{equation}
\label{eq:nmpc}
\begin{aligned}
\min_{\substack{\mathbf{x}_{0:N},\mathbf{u}_{0:N-1}}}\quad
& \ell_N(\mathbf{x}_N)
  + \sum_{k=0}^{N-1}\ell_k(\mathbf{x}_k,\mathbf{u}_k) \\
\text{subject to}\quad
& \mathbf{x}_0 = \mathbf{x}, \\
& \mathbf{x}_{k+1}=\mathcal{F}(\mathbf{x}_k,\mathbf{u}_k), ~k = 0,\ldots, N-1,\\
& \mathbf{g}(\mathbf{x}_k,\mathbf{u}_k) \le 0,
~ k=0,\ldots,N-1,
\end{aligned}
\end{equation}
where ${\mathbf{x}}$ is the current state and $[\mathbf{x}_{0:N},\mathbf{u}_{0:N-1}]$ denote the
predicted states and the control sequence. The functions $\ell_k$ and $\ell_N$ are the
running and terminal costs, respectively. The constraint $\mathbf{x}_{k+1} =\mathcal{F}(\mathbf{x}_k,\mathbf{u}_k)$ 
represents the hybrid dynamics of the quadrotor-payload system.  State and input constraints are defined by $\mathbf{g}(\mathbf{x}_k,\mathbf{u}_k)$.
\subsubsection{Cost Functions}
\label{sec:timpc-costs}
We penalize the quadrotor pose, linear velocity, and angular
velocity errors, together with the payload position and velocity
errors. A superscript $d$ denotes a desired value for the quadrotor or payload. 

The quadrotor and the payload tracking errors can be defined as follows:
\begin{subequations}
\label{eq:velocity-payload-errors}
\begin{align}
\mathbf{e}_{\mathbf{p}_Q,k}
&=
  (\matR_k^d)^\top(\vecp_{Q,k}^d-\vecp_{Q,k})\\
\mathbf{e}_{\mathbf{R}_Q,k}
&=\operatorname{Log}\!\left((\matR_k^d)^\top\matR_k\right)^\vee\\
\mathbf{e}_{\mathbf{v}_Q,k}&=\vecv_{Q,k}^d - \vecv_{Q,k},\\
\mathbf{e}_{\bm{\omega}_Q,k}&=\vecomega_{Q,k}^d -\vecomega_{Q,k},\\
\mathbf{e}_{\mathbf{p}_L,k}&=\vecp_{L,k}^d - \vecp_{L,k},\\
\mathbf{e}_{\mathbf{v}_L,k}&=\vecv_{L,k}^d - \vecv_{L,k}.
\end{align}
\end{subequations}
where $\operatorname{Log}$ extracts the minimal representation of the orientation error in the Lie algebra of 
$\SOthree$. The quadrotor translational error component is expressed in the desired
body frame.  
We can compactly write the quadrotor and payload errors as
{\setlength{\arraycolsep}{3pt}
\begin{equation}
\mathbf{e}_k=
\begin{bmatrix}
\mathbf{e}_{\mathbf{p}_Q,k}^\top & \mathbf{e}_{\mathbf{R}_Q,k}^\top &
\mathbf{e}_{\mathbf{v}_Q,k}^\top & \mathbf{e}_{\bm{\omega}_Q,k}^\top &
\mathbf{e}_{\mathbf{p}_L,k}^\top & \mathbf{e}_{\mathbf{v}_L,k}^\top
\end{bmatrix}^{\top}\in\realnum{18}.
\label{eq:stacked-tracking-error}
\end{equation}
}
Additionally, the control input error is
defined as $\mathbf{e}_{\mathbf{u},k}=\mathbf{u}_k^{d}-\mathbf{u}_k\in\realnum{4}$,
where $\mathbf{u}_k^d$ is a reference thrust--torque command.
Therefore, the running and terminal costs are
\begin{subequations}
\label{eq:timpc-costs}
\begin{align}
\ell_k(\mathbf{x}_k,\mathbf{u}_k)
&=\frac12\|\mathbf{e}_k\|_{\matW_x}^{2}
 +\frac12\|\mathbf{e}_{u,k}\|_{\matW_u}^{2},\\
\ell_N(\mathbf{x}_N)
&=\frac12\|\mathbf{e}_N\|_{\matW_x}^{2}.
\end{align}
\end{subequations}
Here, $\matW_x\in\realnum{18\times18} \succ 0$ and
$\matW_u\in\realnum{4\times4} \succ 0$ are symmetric positive-definite weight
matrices that we can define as follows:
$$
\matW_x:=\operatorname{blkdiag}
\left(
    \matW_{{\mathbf{p}_Q}},\,
    \matW_{{\mathbf{R}_Q}},\,
    \matW_{\mathbf{v}_Q},\,
     \matW_{\bm{\omega}_Q},\,
     \matW_{\mathbf{p}_L},\,
     \matW_{\mathbf{v}_L}
\right),
$$
$$
\matW_u:=\operatorname{blkdiag}
\left(
    \matW_{\thrust},\,
    \matW_{\vectau}\,
\right).
$$
\subsubsection{Tension-Implicit Model for Quadrotors with Cable-Suspended Loads}
Here, we present  the system's
hybrid dynamics. Substituting $\cableimpulse=\lagmult$ \eqref{eq:single_solution_tension} into
\eqref{eq:coupled_dynamics_impulse} yields a closed-form discrete-time
transition map, compactly expressed as
\begin{subequations}
\label{eq:transition_map}
\begin{align}
\mathbf{x}_{k+1} &= \mathcal{F}(\mathbf{x}_k, \mathbf{u}_k), \\
\mathbf{x}_k &= \begin{bmatrix}
    \genconfig^{\top}_k & \genvel^{\top}_k
\end{bmatrix}^{\top}, \\
\mathbf{u} &= \actforce,
\end{align}
\end{subequations}
where $\mathbf{x}$ denotes the system state and $\mathbf{u}$ denotes
the control input. The transition map in \eqref{eq:transition_map}
provides a unified prediction model for the quadrotor--payload
system across taut and slack cable modes.
This differs from predictive control formulations based on detected
cable modes or mode sequences using nominal control
inputs~\cite{sarvaiya2025hpa,recalde2026eshpc,wang2024impactor}.
The state and input Jacobians required by Box-FDDP
are computed by differentiating
\eqref{eq:transition_map}.

\subsubsection{Constraints}
In addition, control input constraints are imposed to ensure feasibility within predefined bounds. These conditions can be compactly expressed as:
\begin{equation}\label{eq:conditions}
  \mathbf{g}({\mathbf{x}_k}, {\mathbf{u}_k}) \leq 0,\,\,\,  
\mathbf{g}({\mathbf{x}_k}, {\mathbf{u}_k}):= \begin{bmatrix}
    {\mathbf{u}_k} -  {\mathbf{u}}_{\max} \\
    -{\mathbf{u}_k} +  {\mathbf{u}}_{\min}
\end{bmatrix},
\end{equation} 
where 
$\mathbf{u}_{\min}$ and $\mathbf{u}_{\max}$ define
bounds on the collective thrust and body torques.

\begin{algorithm}[h]
\small
\DontPrintSemicolon
\caption{\textbf{TI-MPC} via Box-FDDP}
\label{alg:ti-mpc-box-fddp}

\KwIn{Current state $\mathbf{x}$, nominal trajectories
$(\bar{\mathbf{x}}_{0:N},\bar{\mathbf{u}}_{0:N-1})$,
and maximum iterations $I_{\max}$.}

$\bar{\mathbf{x}}_0\leftarrow\mathbf{x}$\;
$\bar{\mathbf{u}}_k\leftarrow
\Pi_{\mathcal{U}}(\bar{\mathbf{u}}_k)$,
$k=0,\ldots,N-1$\;

\For{$i=1,\ldots,I_{\max}$}{
 \textbf{Cost and dynamics evaluation:}\;

 \For{$k=0,\ldots,N-1$}{
  Evaluate $\mathbf{e}_k$ and $\mathbf{e}_{\mathbf{u},k}$
  at $(\bar{\mathbf{x}}_k,\bar{\mathbf{u}}_k)$\;

  $\ell_k
  =\tfrac12\|\mathbf{e}_k\|_{\matW_x}^{2}
   +\tfrac12\|\mathbf{e}_{\mathbf{u},k}\|_{\matW_u}^{2}$\;

  $\mathbf{d}_{k+1}
  =\mathcal{F}(\bar{\mathbf{x}}_k,\bar{\mathbf{u}}_k)
   \boxminus\bar{\mathbf{x}}_{k+1}$\;

  Evaluate derivatives at the nominal state and input:\;
  $\begin{aligned}
  \mathbf{F}_{x,k}
  &=\frac{\partial\mathcal{F}}{\partial\mathbf{x}},
  &\mathbf{F}_{u,k}
  &=\frac{\partial\mathcal{F}}{\partial\mathbf{u}},\\
  \nabla_x\ell_k
  &=\left(\frac{\partial\ell_k}
                 {\partial\mathbf{x}}\right)^{\!\top},
  &\nabla_u\ell_k
  &=\left(\frac{\partial\ell_k}
                 {\partial\mathbf{u}}\right)^{\!\top}.
  \end{aligned}$\;

  Evaluate the Gauss--Newton cost Hessian blocks
  $\nabla_x^2\ell_k$, $\nabla_u^2\ell_k$,
  and $\nabla_{ux}\ell_k$\;
 }

 Evaluate $\mathbf{e}_N$ at $\bar{\mathbf{x}}_N$ $\ell_N=\tfrac12\|\mathbf{e}_N\|_{\matW_x}^{2}$\;
 Evaluate $\nabla_x\ell_N$ and the Gauss--Newton
 Hessian $\nabla_x^2\ell_N$\;
 Determine dynamic feasibility from $\mathbf{d}_{1:N}$\;
 \textbf{Backward pass:}\;
 $\nabla_xV_N=\nabla_x\ell_N$,
 $\nabla_x^2V_N=\nabla_x^2\ell_N$\;

 \For{$k=N-1,\ldots,0$}{
  $\widetilde{\nabla_xV}_{k+1}
  =\nabla_xV_{k+1}
   +\nabla_x^2V_{k+1}\mathbf{d}_{k+1}$\;

  $\begin{aligned}
  \nabla_x\mathcal{Q}_k
  &=\nabla_x\ell_k
   +\mathbf{F}_{x,k}^{\top}
    \widetilde{\nabla_xV}_{k+1},\\
  \nabla_u\mathcal{Q}_k
  &=\nabla_u\ell_k
   +\mathbf{F}_{u,k}^{\top}
    \widetilde{\nabla_xV}_{k+1},\\
  \nabla_x^2\mathcal{Q}_k
  &=\nabla_x^2\ell_k
   +\mathbf{F}_{x,k}^{\top}
    \nabla_x^2V_{k+1}\mathbf{F}_{x,k},\\
  \nabla_u^2\mathcal{Q}_k
  &=\nabla_u^2\ell_k
   +\mathbf{F}_{u,k}^{\top}
    \nabla_x^2V_{k+1}\mathbf{F}_{u,k},\\
  \nabla_{ux}\mathcal{Q}_k
  &=\nabla_{ux}\ell_k
   +\mathbf{F}_{u,k}^{\top}
    \nabla_x^2V_{k+1}\mathbf{F}_{x,k}.
  \end{aligned}$\;

  Apply curvature regularization as needed to ensure
  $\nabla_u^2\mathcal{Q}_k\succ0$\;

  \eIf{the nominal trajectory is dynamically infeasible}{
   Compute $\mathbf{k}_k,\mathbf{K}_k$ using
   \eqref{eq:fddp-unconstrained-gains}\;
  }{
   Compute $\mathbf{k}_k$ by solving
   \eqref{eq:fddp-box-qp}\;
   Compute $\mathbf{K}_k$ on the free control components\;
  }

  Update $\nabla_xV_k,\nabla_x^2V_k$
  using 
  $\delta\mathbf{u}_k
   =\mathbf{k}_k+\mathbf{K}_k\delta\mathbf{x}_k$\;
 }

 \textbf{Forward pass:}\;
 \For{$\alpha\in\{1,\frac12,\frac14,\ldots\}$,
       $\alpha\geq\alpha_{\min}$}{
  $\mathbf{x}^{\mathrm{new}}_0=\mathbf{x}$\;

  \For{$k=0,\ldots,N-1$}{
   $\delta\mathbf{x}^{\mathrm{new}}_k
    =\mathbf{x}^{\mathrm{new}}_k
     \boxminus\bar{\mathbf{x}}_k$\;

   $\mathbf{u}^{\mathrm{new}}_k
    =\Pi_{\mathcal{U}}\!\left(
     \bar{\mathbf{u}}_k+\alpha\mathbf{k}_k
     +\mathbf{K}_k\delta\mathbf{x}^{\mathrm{new}}_k
     \right)$\;

   $\begin{aligned}
   \mathbf{x}^{\mathrm{new}}_{k+1}
   ={}&\mathcal{F}\!\left(
       \mathbf{x}^{\mathrm{new}}_k,
       \mathbf{u}^{\mathrm{new}}_k\right)
      \boxplus[(\alpha-1)\mathbf{d}_{k+1}]
   \end{aligned}$\;
  }

  Evaluate the candidate trajectory cost using
  \eqref{eq:timpc-costs}\;

  \If{the Box-FDDP step-acceptance test is satisfied}{
   $(\bar{\mathbf{x}},\bar{\mathbf{u}})
   \leftarrow
   (\mathbf{x}^{\mathrm{new}},\mathbf{u}^{\mathrm{new}})$\;
   Exit the line search\;
  }
 }
 Retain the nominal trajectory if no step is accepted\;
}
\KwOut{Control input and
predicted states $(\bar{\mathbf{x}}_{0:N},\bar{\mathbf{u}}_{0:N-1})$.}
\end{algorithm}
\vspace{-12pt}
\subsection{\textbf{TI-MPC} via Box-FDDP}
\label{sec:box-fddp}
We solve \eqref{eq:nmpc} using Box-FDDP~\cite{Mastalli2022},
which combines a feasibility-driven search with an active-set
treatment of control bounds. The value function satisfies
the Bellman recursion
\begin{subequations}
\label{eq:bellman-timpc}
\begin{align}
V_k(\mathbf{x})
&=\min_{\mathbf{u}\in\mathcal{U}}
\mathcal{Q}_k(\mathbf{x},\mathbf{u}),\\
\mathcal{Q}_k(\mathbf{x},\mathbf{u})
&=\ell_k(\mathbf{x},\mathbf{u})
+V_{k+1}\!\left(\mathcal{F}(\mathbf{x},\mathbf{u})\right),
\end{align}
\end{subequations}
with terminal condition $V_N=\ell_N$.
Here, $V_k$ denotes the optimal cost-to-go,
$\mathcal{Q}_k$ is the action-value function, and
$\mathcal{U}=\{\mathbf{u}:
\mathbf{u}_{\min}\leq\mathbf{u}\leq\mathbf{u}_{\max}\}$
is the admissible control set.

At each iteration, Box-FDDP constructs a local quadratic
approximation of the action-value function along the nominal
state and control trajectories
$(\bar{\mathbf{x}}_{0:N},\bar{\mathbf{u}}_{0:N-1})$.
We define the state and control perturbations as
$\delta\mathbf{x}=\mathbf{x}\boxminus\bar{\mathbf{x}}$
and $\delta\mathbf{u}=\mathbf{u}-\bar{\mathbf{u}}$.
The operators $\boxplus$ and $\boxminus$ denote a
retraction and its local inverse on $\configspace$,
respectively. Omitting the stage index for brevity,
the local approximation is
\begin{equation}
\mathcal{Q}(\mathbf{x},\mathbf{u})
\simeq
\mathcal{Q}(\bar{\mathbf{x}},\bar{\mathbf{u}})
+\Delta\mathcal{Q},
\end{equation}
where
{\setlength{\arraycolsep}{2pt}
\begin{equation}
\Delta\mathcal{Q}
=\frac12
\begin{bmatrix}
1\\ \delta\mathbf{x}\\ \delta\mathbf{u}
\end{bmatrix}^{\!\top}
\begin{bmatrix}
0
&(\nabla_x\mathcal{Q})^\top
&(\nabla_u\mathcal{Q})^\top\\
\nabla_x\mathcal{Q}
&\nabla_x^2\mathcal{Q}
&\nabla_{xu}\mathcal{Q}\\
\nabla_u\mathcal{Q}
&\nabla_{ux}\mathcal{Q}
&\nabla_u^2\mathcal{Q}
\end{bmatrix}
\begin{bmatrix}
1\\ \delta\mathbf{x}\\ \delta\mathbf{u}
\end{bmatrix}.
\label{eq:ddp-quadratic-model}
\end{equation}
}
We use Gauss--Newton approximations of the tracking-cost
Hessians and omit second-order derivatives of the dynamics.
\paragraph{Backward pass}
To accommodate dynamically infeasible nominal trajectories,
Box-FDDP accounts for the dynamics gaps
\begin{equation}
\mathbf{d}_{k+1}
=
\mathcal{F}(\bar{\mathbf{x}}_k,\bar{\mathbf{u}}_k)
\boxminus\bar{\mathbf{x}}_{k+1}.
\label{eq:fddp-defect}
\end{equation}
Within the local quadratic model, these gaps shift the
next-stage value gradient according to
\begin{equation}
\widetilde{\nabla_x V}_{k+1}
=
\nabla_x V_{k+1}
+
\nabla_x^2 V_{k+1}\mathbf{d}_{k+1}.
\label{eq:fddp-shifted-gradient}
\end{equation}
The shifted gradient is used to construct the action-value
derivatives from the cost derivatives and transition-map
Jacobians, as detailed in
Algorithm~\ref{alg:ti-mpc-box-fddp}.

For the unconstrained local subproblem, minimizing
\eqref{eq:ddp-quadratic-model} yields the control increment
$\delta\mathbf{u}^{*}
=\mathbf{k}+\mathbf{K}\delta\mathbf{x}$, with
\begin{equation}
\begin{aligned}
\mathbf{k}
&=-(\nabla_u^2\mathcal{Q})^{-1}
   \nabla_u\mathcal{Q},\\
\mathbf{K}
&=-(\nabla_u^2\mathcal{Q})^{-1}
   \nabla_{ux}\mathcal{Q},
\end{aligned}
\label{eq:fddp-unconstrained-gains}
\end{equation}
where $\mathbf{k}$ and $\mathbf{K}$ are the feedforward
direction and feedback gain, respectively.

Box-FDDP uses this unconstrained search direction during
feasibility-driven iterations. Once the nominal trajectory
is dynamically feasible, it computes the feedforward
direction by solving the box-constrained quadratic subproblem
\begin{equation}
\begin{aligned}
\mathbf{k}
=\underset{\delta\mathbf{u}}{\arg\min}\quad
&(\nabla_u\mathcal{Q})^\top\delta\mathbf{u}
+\frac12\delta\mathbf{u}^\top
\nabla_u^2\mathcal{Q}\,\delta\mathbf{u}\\
\text{subject to}\quad
&\mathbf{u}_{\min}-\bar{\mathbf{u}}
\leq\delta\mathbf{u}
\leq\mathbf{u}_{\max}-\bar{\mathbf{u}}.
\end{aligned}
\label{eq:fddp-box-qp}
\end{equation}
The feedback gain is computed on the free control components,
with zero rows for components clamped at their bounds.

\paragraph{Forward pass}
The forward pass uses a backtracking line search to evaluate
candidate trajectories. For a step length $\alpha\in(0,1]$,
the candidate trajectory is initialized at the current state,
$\mathbf{x}^{\mathrm{new}}_0=\mathbf{x}$,
and propagated according to
\begin{subequations}
\label{eq:fddp-forward}
\begin{align}
\delta\mathbf{x}^{\mathrm{new}}_k
&=\mathbf{x}^{\mathrm{new}}_k
  \boxminus\bar{\mathbf{x}}_k,\\
\mathbf{u}^{\mathrm{new}}_k
&=\Pi_{\mathcal{U}}\!\left(
\bar{\mathbf{u}}_k+\alpha\mathbf{k}_k
+\mathbf{K}_k\delta\mathbf{x}^{\mathrm{new}}_k
\right),\\
\mathbf{x}^{\mathrm{new}}_{k+1}
&=\mathcal{F}\!\left(
\mathbf{x}^{\mathrm{new}}_k,
\mathbf{u}^{\mathrm{new}}_k
\right)
\boxplus\left[(\alpha-1)\mathbf{d}_{k+1}\right],
\end{align}
\end{subequations}
where $\Pi_{\mathcal{U}}$ denotes component-wise projection
onto the actuator bounds. This projection is applied
during both feasibility-driven and control-bounded iterations.
When $\alpha=1$, the gap correction vanishes, yielding
a dynamically feasible rollout of the prediction model.
The candidate cost is evaluated using \eqref{eq:timpc-costs},
and the nominal trajectory is updated when the
Box-FDDP step-acceptance criterion is satisfied.

The transition map in \eqref{eq:transition_map} is
evaluated during the forward pass and differentiated
to construct the backward-pass model.
Consequently, the cable impulse is recomputed using
\eqref{eq:single_solution_tension} as the candidate states
and control inputs change.
Algorithm~\ref{alg:ti-mpc-box-fddp} summarizes the resulting
\textbf{TI-MPC} procedure.
 \vspace{-10pt}
\section{Implementation Details}
\label{sec:Implementation_details}

\subsection{Control Implementations}
\label{sec:control_implementations}
We evaluate \textbf{TI-MPC}'s ability to anticipate
slack--taut transitions and incorporate their effects
into the optimized control sequence for a quadrotor
with a cable-suspended payload.
We compare TI-MPC with HPA-MPC, a hybrid MPC baseline
adapted from~\cite{sarvaiya2025hpa}, in simulation and
hardware, and with FLARE~\cite{Cao2026}, a reinforcement
learning framework for payload transportation, in simulation.

HPA-MPC holds the detected cable mode fixed throughout
the prediction horizon. In our implementation, the cable
is classified as slack when
$\|\loadpos-\robotpos\|<\cablelength-\epsilon$;
otherwise, taut-mode dynamics are used.
The tolerance $\epsilon$ is selected empirically to reduce
false slack-mode detections caused by measurement errors.
We omit the payload-visibility cost to focus the comparison
on control across slack--taut transitions.
IMPACTOR~\cite{wang2024impactor} also uses mode-conditioned
dynamics but additionally forecasts a cable-mode sequence.
However, we could not locate the forecasting routine
described in its Algorithm~2 in the publicly available
\href{https://github.com/HKUST-Aerial-Robotics/IMPACTOR}{repository}.
We therefore use HPA-MPC as the hybrid MPC baseline
and exclude IMPACTOR from the comparisons.

We train FLARE using the authors' publicly available
\href{https://github.com/BEI11HAI/Flare}{code}, retaining
the original reward formulation and training procedure.
Training uses Proximal Policy Optimization across
$4096$ parallel environments, with hyperparameters
listed in Table~\ref{tab:flare_ppo_hyperparameters}.
We replace Genesis~\cite{Genesis} with our MuJoCo
environment~\cite{mujoco} implemented within
MJLab~\cite{mjlab}, described in
Section~\ref{sec:simulation_environment}.
A spatial tendon with a length limit replaces the original
chain of rigid links and damped revolute joints, accommodating
slack--taut transitions under the massless-cable assumption
without internal cable degrees of freedom.
Physics is integrated at $400\,\mathrm{Hz}$ and the policy
executes at $100\,\mathrm{Hz}$, with our body-rate controller
replacing FLARE's original low-level controller.

\begin{table}[t]
\caption{PPO Training Hyperparameters for the FLARE Policy}
\label{tab:flare_ppo_hyperparameters}
\centering
\begingroup
\small
\renewcommand{\arraystretch}{1.15}
\setlength{\tabcolsep}{4pt}
\begin{tabularx}{\columnwidth}{
@{}>{\raggedright\arraybackslash}X c@{}}
\toprule
\textbf{Hyperparameter} & \textbf{Value}\\
\midrule
Parallel environments & $4096$\\
Rollout steps per environment & $100$\\
Training iterations & $800$\\
Initial learning rate (adaptive) & $10^{-4}$\\
PPO clipping parameter, $\epsilon$ & $0.2$\\
Discount factor, $\gamma$ & $0.99$\\
GAE parameter, $\lambda$ & $0.95$\\
Entropy coefficient & $5\times10^{-4}$\\
Target KL divergence & $0.01$\\
Random seed & $42$\\
\bottomrule
\end{tabularx}
\endgroup
\vspace{-15pt}
\end{table}
At the beginning of each episode, we sample the cable
direction uniformly within a cone of half-angle $20^\circ$
and the payload target from
$[-1.5,-1.5,0.5]\mathrm{m}$ to $[1.5,1.5,1.5]\,\mathrm{m}$ in $\worldf$.
A target is considered reached when the payload is
within $0.20\,\mathrm{m}$ of the desired position~\cite{Cao2026}.
The actor maps a $26$-dimensional observation to thrust
and body-rate commands using two hidden layers of
$128$ units with $\tanh$ activations. Actions are scaled
from $[-1,1]$ to a maximum thrust of $82\,\mathrm{N}$
and body-rate limits of $\pm8\,\mathrm{rad/s}$.
The reward combines payload progress, action smoothness,
yaw alignment, angular-rate regularization, cable-angle
safety, and a crash penalty. After training, we export
the actor to ONNX and keep its parameters fixed.
Inference runs on the CPU using the ONNX Runtime C++ API.

All three controllers run in C++ within ROS~2 at a
configured update rate of $100\,\mathrm{Hz}$.
\textbf{TI-MPC} uses Box-FDDP~\cite{Mastalli2022}
(Algorithm~\ref{alg:ti-mpc-box-fddp}) with state and
input Jacobians and warm starts from the previous solution.
HPA-MPC uses sequential quadratic programming with
real-time iteration (SQP-RTI) in
\texttt{acados}~\cite{Verschueren2021}, with HPIPM solving
the fully condensed quadratic subproblems.
Comparisons use HPA-MPC and FLARE in simulation,
and HPA-MPC in hardware. 
 \vspace{-10pt}
\subsection{Simulation Environment}
\label{sec:simulation_environment}
\begin{table}[t]
\caption{Nominal Simulation Parameters}
\label{tab:simulation_parameters}
\centering
\begingroup
\small
\renewcommand{\arraystretch}{1.15}
\setlength{\tabcolsep}{4pt}
\begin{tabularx}{\columnwidth}{
@{}>{\raggedright\arraybackslash}X c@{}}
\toprule
\textbf{Parameter} & \textbf{Value}\\
\midrule
Quadrotor mass, $\robotmass$ $(\mathrm{kg})$
& $0.90$\\
Payload mass, $\loadmass$ $(\mathrm{kg})$
& $0.20$\\
Quadrotor inertia, $\robotinertia$ $(\mathrm{kg\,m^2})$
& $\begin{gathered}
\operatorname{diag}(4.5,\,4.5,\,2.8)\times10^{-3}
\end{gathered}$\\
Cable length, $\cablelength$ $(\mathrm{m})$
& $0.93$\\
Attachment offset, $\attachmentoffset$ $(\mathrm{m})$
& $[0,\;0,\;-0.07]^\top$\\
Integration step, $\timestep_{\mathrm{sim}}$ $(\mathrm{s})$
& $0.0025$\\
Air density $(\mathrm{kg/m^3})$
& $1.225$\\
Dynamic viscosity $(\mathrm{Pa\,s})$
& $1.8\times10^{-5}$\\
Payload linear damping $(\mathrm{kg/s})$
& $0.06\,\mathbf I_3$\\
\midrule
Quadrotor and payload odometry $(\mathrm{Hz})$
& $240$\\
IMU publication rate $(\mathrm{Hz})$
& $350$\\
Body-rate controller $(\mathrm{Hz})$
& $240$\\
\bottomrule
\end{tabularx}
\endgroup
\vspace{-15pt}
\end{table}
The simulation experiments presented in
Section~\ref{sec:Simulation_experiments} are conducted
in our custom MuJoCo-based aerial robotics environment,
which uses a fourth-order Runge--Kutta (RK4) integrator
with a time step of
$\timestep_{\mathrm{sim}}=0.0025\,\mathrm{s}$.
The parameters of the simulation are summarized in
Table~\ref{tab:simulation_parameters}.
The aerodynamic forces and moments acting on the quadrotor are modeled using MuJoCo’s ellipsoid-based fluid dynamics formulation. 
In addition, the payload is modeled as being subject to translational fluid effects.

The configured publication rates are $240\,\mathrm{Hz}$
for quadrotor and payload odometry and $350\,\mathrm{Hz}$
for the IMU. 
A body-rate controller configured at $240\,\mathrm{Hz}$
approximates the low-level angular-rate tracking dynamics
of standard flight controllers. The simulator additionally
supports control allocation to individual rotors and
first-order rotor angular-speed dynamics~\cite{motor}. The actuator model includes an $18\,\mathrm{ms}$ command
delay and a $25\,\mathrm{ms}$ first-order motor time constant.
\vspace{-15pt}
\subsection{MPC Tuning}
\label{sec:mpc_tuning}
Table~\ref{tab:controller_settings} summarizes the MPC
settings used in the simulation and real-world experiments. Both controllers
use $N=31$ prediction intervals of duration
$\timestep=0.05\,\mathrm{s}$, yielding a prediction horizon
of $1.55\,\mathrm{s}$.
For \textbf{TI-MPC}, the cable barrier parameter
$\barrierparam=5\times10^{-5}$ was selected empirically
to regularize the cable interaction model, yielding
differentiable prediction dynamics for gradient-based
optimization across slack--taut transitions.
\begin{table}[t]
\caption{Simulation and Real-world MPC Settings for \textbf{TI-MPC} and HPA-MPC}
\label{tab:controller_settings}
\centering
\begingroup
\small
\renewcommand{\arraystretch}{1.15}
\setlength{\tabcolsep}{4pt}
\begin{tabularx}{\columnwidth}{@{}X c c@{}}
\toprule
\textbf{Setting} & \textbf{TI-MPC} & \textbf{HPA-MPC}\\
\midrule
Solver & Box-FDDP & SQP-RTI\\
Prediction intervals, $N$ & $31$ & $31$\\
Prediction step, $\timestep$ $(\mathrm{s})$
& $0.05$ & $0.05$\\
Horizon, $N\timestep$ $(\mathrm{s})$
& $1.55$ & $1.55$\\
Control period $(\mathrm{s})$
& $0.01$ & $0.01$\\
Cable barrier parameter, $\barrierparam$
& $5\times10^{-5}$ & ---\\
Cable length $(\mathrm{m})$
& $0.93$ & $1.0$\\
Attachment offset $(\mathrm{m})$
& $[0,0,-0.07]^\top$ & $\mathbf 0$\\
Payload drag, $\payloaddrag$ $(\mathrm{kg/s})$
& $\begin{gathered}
\operatorname{diag}
(0.015,0.015,0.01)
\end{gathered}$ & $\mathbf 0$\\
Thrust bound $(\mathrm{N})$
& $[2,82]$ & $[2,82]$\\
Body-torque bounds $(\mathrm{N\,m})$
& $\pm0.4$ & $\pm0.4$\\
Threshold, $\epsilon$ $(\mathrm{m})$
& --- & $0.05$\\
\bottomrule
\end{tabularx}
\par\smallskip
\begin{minipage}{\columnwidth}
\footnotesize
The symbol --- denotes a parameter that is not applicable.
\end{minipage}
\endgroup
\vspace{-15pt}
\end{table}
The weights for the running and terminal costs
are listed in Table~\ref{tab:controller_weights}.
The same entries are used for \textbf{TI-MPC} and HPA-MPC in the
simulation and real-world experiments. 
 \vspace{-10pt}
\subsection{Trajectory Generation}
\label{sec:trajectory_generation}
Reference trajectories containing slack--taut transitions
are generated offline by solving a multiphase optimal
control problem in
\texttt{acados}~\cite{Verschueren2021, FreyMultiPhase}.
All phases use our differentiable prediction model
in \eqref{eq:transition_map}. A prescribed
taut--slack--taut schedule is imposed through
phase-dependent bounds on cable separation and
cable tension. Near-taut phases constrain
the separation to the cable length, whereas
the slack phase requires a shorter separation and
low tension.
This cable-mode sequence is prescribed only during
offline reference generation. During online optimization,
\textbf{TI-MPC} recomputes the cable impulse from the
candidate state and control input at each prediction
stage, allowing the predicted cable modes to evolve
independently of the prescribed sequence.

As in IMPACTOR~\cite{wang2024impactor}, trajectory generation
starts from a geometric initial guess that is refined
through nonlinear optimization. We construct this guess
by interpolating between the prescribed initial and final
positions. We generate two reference trajectories, denoted
\emph{Slow} and \emph{Fast}. Both references are used in
the simulation and real-world experiments reported in
Sections~\ref{sec:trajectory_tracking_with_slack_taut_transitions_simulation}
and~\ref{sec:trajectory_tracking_with_slack_taut_transitions_real}.

\begin{table}[t]
\caption{Simulation and Real-World Cost Weights for
TI-MPC and HPA-MPC}
\label{tab:controller_weights}
\centering
\begingroup
\small
\renewcommand{\arraystretch}{1.15}
\setlength{\tabcolsep}{4pt}
\begin{tabularx}{\columnwidth}{
@{}>{\raggedright\arraybackslash}X c@{}}
\toprule
\textbf{Weight} & \textbf{TI-MPC/HPA-MPC}\\
\midrule
Quadrotor position, $\matW_{\mathbf p_Q}$
& $\operatorname{diag}(10,10,10)$\\
Quadrotor orientation, $\matW_{\mathbf R_Q}$
& $\operatorname{diag}(20,20,20)$\\
Quadrotor linear velocity, $\matW_{\mathbf v_Q}$
& $\operatorname{diag}(1,1,1)$\\
Quadrotor angular velocity, $\matW_{\bm{\omega}_Q}$
& $\operatorname{diag}(2,2,2)$\\
Payload position, $\matW_{\mathbf p_L}$
& $\operatorname{diag}(300,300,300)$\\
Payload linear velocity, $\matW_{\mathbf v_L}$
& $\operatorname{diag}(4,4,1)$\\
Control effort, $\matW_u$
& $\operatorname{diag}(0.5,0.1,0.1,0.1)$\\
\bottomrule
\end{tabularx}
\endgroup
 \vspace{-15pt}
\end{table}
 \vspace{-10pt}
\subsection{Experimental Platform}
\label{sec:experimental_platform}
Real-world experiments (see Section \ref{sec:real_world_experiments}) are conducted in an
$11\,\mathrm{m}\times4.5\,\mathrm{m}\times3.65\,\mathrm{m}$
netted flight arena equipped with a Vicon motion-capture
system. Quadrotor and payload pose measurements are processed by a motion-capture system and a state-estimation pipeline to generate odometry at a configured update rate of $240\,\mathrm{Hz}$.
Cable tension is estimated from the payload's linear momentum balance by projecting the gravity-compensated inertial force toward the quadrotor attachment point.
\textbf{TI-MPC} and HPA-MPC controllers obtain quadrotor angular velocity from the flight controller IMU.

Our custom quadrotor incorporates an NVIDIA Jetson Orin NX
onboard computer and a Betaflight-based flight controller.
The low-level body-rate controller employs incremental
nonlinear dynamic inversion (INDI) at $500\,\mathrm{Hz}$
on the flight controller.
Each controller sends thrust $\thrust^{c}$ and body-rate $\vecomega_{Q}^c$ commands  to
the flight controller, which performs low-level angular-rate
control. For \textbf{TI-MPC} and HPA-MPC, the body-rate
commands are obtained from the predicted states.
Additionally, the real-world experiments use the same
quadrotor mass and inertia, payload mass, and cable length
as the simulations (see Table~\ref{tab:simulation_parameters}).
The payload mass is varied only in the experiments described
in Section~\ref{sec:trajectory_tracking_with_slack_taut_transitions_different_mass_real},
where we evaluate payload masses of $0.200\,\mathrm{kg}$,
$0.345\,\mathrm{kg}$, and $0.415\,\mathrm{kg}$.
\begin{figure*}[t]
    \centering
\includegraphics[width=0.9\textwidth]{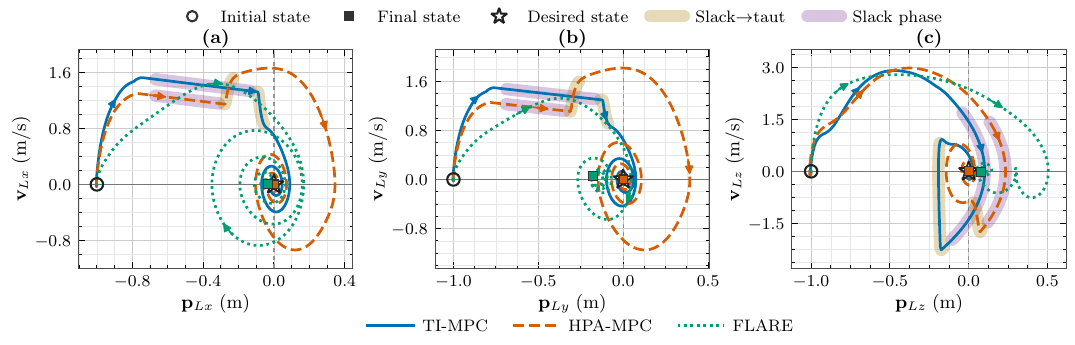}
    \caption{Payload phase portraits during position regulation in simulation from a
common, initially taut configuration. Panels \textbf{(a)},
\textbf{(b)}, and \textbf{(c)} show the position--velocity
responses along the $x$, $y$, and $z$ axes, respectively.
Circles mark the initial states, squares the final states,
and stars the desired equilibrium. Highlighted segments
identify the slack phase in purple and
slack-to-taut transitions in yellow.}
\label{fig:payload_phase_portraits}
    \label{fig:phase_portrait}
     \vspace{-15pt}
\end{figure*}
\section{Simulation Experiments}
\label{sec:Simulation_experiments}
We compare \textbf{TI-MPC} with HPA-MPC and FLARE in controlled
simulation experiments to address the following research
questions:
\begin{enumerate}
    \item How do the three controllers compare in payload position regulation accuracy and settling time under nominal conditions with an initially taut cable?
    \item How do \textbf{TI-MPC} and HPA-MPC account for slack--taut transitions within the prediction horizon, and how closely do their predictions agree with the  quadrotor--payload motion under nominal conditions?
    \item How do the three controllers compare in payload position regulation accuracy 
    across different initial conditions and under plant--model mismatch?
    \item How do \textbf{TI-MPC} and HPA-MPC compare in trajectory-tracking accuracy during maneuvers involving slack--taut transitions under both nominal conditions and plant--model mismatch?
\end{enumerate}
Simulation experiments use the nominal system and simulator
parameters listed in Table~\ref{tab:simulation_parameters}.
We modify the plant parameters only for the robustness
study, independently varying the simulated quadrotor mass,
payload mass, and quadrotor inertia matrix by $\pm20\%$
relative to their nominal values.
The solver settings and cost weights for \textbf{TI-MPC}
and HPA-MPC are summarized in
Table~\ref{tab:controller_settings} and
Table~\ref{tab:controller_weights}, respectively.
Both controllers retain their nominal model parameters
and controller settings across all the different simulation experiments.
The trained FLARE policy also remains fixed throughout
the simulation experiments.
 \vspace{-10pt}
\subsection{Position Regulation}
\label{sec:position_regulation_simulation}
\subsubsection{Nominal Conditions}
\label{sec:nominal_conditions}
The first experiment considers payload position regulation
from an initially taut configuration, with an initial position
error of $1\,\mathrm{m}$ along each axis. All controllers start
from the same initial condition and regulate the payload to
the origin while driving the quadrotor to its desired pose.
The desired quadrotor pose is defined by an identity attitude
quaternion and a position directly above the payload reference considering the cable length.
No time-dependent reference trajectory or cable-mode sequence is specified. This experiment evaluates the controllers'
transient regulation performance, settling time and their ability to generate
and handle slack--taut transitions during the regulation
maneuver.

For both the quadrotor and payload, settling time is defined
as the first time the position-error norm enters a tolerance
of $5\%$ of the initial-to-target distance and remains within
this tolerance for at least $0.50\,\mathrm{s}$.

Fig.~\ref{fig:phase_portrait} presents the payload
position--velocity trajectories, with purple and yellow
segments indicating slack motion and slack-to-taut
transitions, respectively.
\textbf{TI-MPC} produces higher initial horizontal payload
velocities toward the origin, which remain approximately
constant during the subsequent slack phase.
At cable engagement, tension produces a rapid velocity
change over a small displacement, as shown by the nearly
vertical segments in Fig.~\ref{fig:phase_portrait}(a,b).
\textbf{TI-MPC} accounts for this transition within its
differentiable tension-implicit model, allowing the optimized
control sequence to accommodate cable-mode changes while
driving the payload toward equilibrium.
The resulting horizontal response exhibits smaller position
overshoot and lower-amplitude oscillations than HPA-MPC.

Although HPA-MPC also generates slack--taut transitions,
its highlighted slack-to-taut transition occurs farther
from the desired horizontal position and is accompanied
by an increase in horizontal velocity. The resulting motion demonstrates larger deviations from the setpoint in both the $x$ and $y$ directions (see Fig.~\ref{fig:phase_portrait}a and Fig.~\ref{fig:phase_portrait}b). These observations highlight
the importance of accounting for the payload motion
during hybrid mode transitions. The evaluated
FLARE policy maintains a taut cable throughout this experiment
and exhibits a less aggressive initial horizontal response
and larger final horizontal position errors (see Fig.~\ref{fig:phase_portrait}a and Fig.~\ref{fig:phase_portrait}b).

\begin{table}[t]
\caption{Simulation Position Regulation Performance}
\label{tab:step_response_metrics}
\centering
\renewcommand{\arraystretch}{1.15}
\setlength{\tabcolsep}{3pt}
\small
\begin{tabularx}{\columnwidth}{@{}>{\raggedright\arraybackslash}X c c c@{}}
\toprule
\textbf{Metric} & \textbf{TI-MPC} & \textbf{HPA-MPC} & \textbf{FLARE}\\
\midrule
Payload position RMSE ($\mathrm{m}$)
& \textcolor{blue}{0.4007} & 0.4421 & 0.5063\\
Quadrotor position RMSE ($\mathrm{m}$)
& \textcolor{blue}{0.3555} & 0.3682 & 0.4240\\
Payload settling time ($\mathrm{s}$)
& \textcolor{blue}{2.248} & 3.260 & \textemdash\\
Quadrotor settling time ($\mathrm{s}$)
& \textcolor{blue}{2.080} & 3.172 & \textemdash\\
Thrust command $\thrust^{c}$ RMS ($\mathrm{N}$)
& 11.250 & 11.249 & \textcolor{blue}{10.791}\\
Angular velocity command $\vecomega_{Q}^c$ RMS ($\mathrm{rad/s}$)
& 1.676 & 1.343 & \textcolor{blue}{0.696}\\
Mean execution time ($\mathrm{ms}$)
& 1.922 & 3.211 & \textcolor{blue}{0.044}\\
\bottomrule
\end{tabularx}
\par\smallskip
\parbox{\columnwidth}{\footnotesize
\textcolor{blue}{Blue} denotes the lowest reported
value in each row.
\textemdash{} indicates that settling time was not observed.
}
\vspace{-15pt}
\end{table}

Table~\ref{tab:step_response_metrics} summarizes the
regulation performance in terms of position
root-mean-square error (RMSE), settling time,
root-mean-square (RMS) of the control actions, and mean
execution time. In this experiment, \textbf{TI-MPC} achieves the
lowest position RMSE for both the payload and quadrotor.
Relative to HPA-MPC and FLARE, the payload position
RMSE decreases by $9.4\%$ and $20.9\%$, respectively,
while the corresponding reductions in quadrotor
position RMSE are $3.4\%$ and $16.2\%$.
\textbf{TI-MPC} also exhibits shorter settling times than HPA-MPC. The settling times of the payload and quadrotor were $2.248\,\mathrm{s}$ and $2.080\,\mathrm{s}$, respectively, representing reductions of $31.0\%$ and $34.4\%$ relative to HPA-MPC.

Relative to HPA-MPC, these improvements are accompanied
by a $24.8\%$ increase in the RMS of the angular velocity command, while the RMS thrust remains nearly
unchanged ($11.250\,\mathrm{N}$ versus
$11.249\,\mathrm{N}$). \textbf{TI-MPC} requires a mean solver
execution time of $1.922\,\mathrm{ms}$, which is
$40.1\%$ lower than that of HPA-MPC.
FLARE achieves the lowest mean execution time and
RMS command magnitudes, but exhibits the largest
payload and quadrotor position RMSE. With FLARE, neither the payload nor the quadrotor satisfies
the settling criterion within the evaluation interval.

\begin{figure*}[t]
    \centering
\includegraphics[width=0.9\textwidth]
{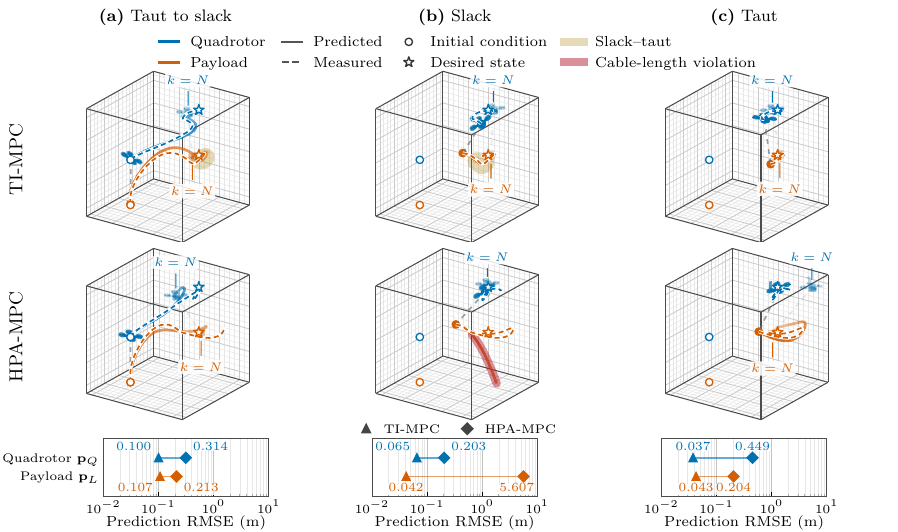}
    \caption{Predicted and measured quadrotor--payload
    trajectories during position regulation using
    \textbf{TI-MPC} (upper row) and HPA-MPC (middle row).
    Predictions are initialized near the
    \textbf{(a)} taut-to-slack transition,
    \textbf{(b)} during slack motion, and in
    \textbf{(c)} taut mode.
    Blue and orange denote quadrotor and payload motion;
    solid and dashed curves denote predicted and measured
    trajectories, respectively.
    Open circles indicate the initial conditions,
    stars indicate the desired states, and $k=N$ denotes
    the prediction-horizon endpoint.
    Yellow highlights slack-to-taut transitions, while
    red identifies the cable-length violation.
    The bottom plots compare position prediction RMSE
    over the $1.55\,\mathrm{s}$ horizon on a
    logarithmic scale; triangles and diamonds
    denote prediction RMSE for \textbf{TI-MPC} and HPA-MPC, respectively.}
\label{fig:timpc_hpc_predictions}
 \vspace{-15pt}
\end{figure*}

\subsubsection{Predictions Across Hybrid Mode Transitions}
\label{sec:prediction_model}
The second experiment evaluates how \textbf{TI-MPC} and HPA-MPC represent
the hybrid mode transitions within the prediction horizon and
how closely their predicted trajectories agree with the
subsequent quadrotor--payload motion under nominal
conditions. Both controllers perform payload position
regulation from an initially taut configuration, with an
initial payload position error of $1\,\mathrm{m}$ along
each axis. FLARE was excluded from this comparison because
its policy directly generates control commands without
producing a predicted state trajectory. Moreover, based on the results in Fig.~\ref{fig:phase_portrait}, we observed that FLARE was unable to generate hybrid-mode transitions.

Fig.~\ref{fig:timpc_hpc_predictions} compares the
predicted trajectories of \textbf{TI-MPC} and HPA-MPC at three
stages of the regulation maneuver: near the
taut-to-slack transition in column~(a), during slack
motion in column~(b), and during taut mode in column~(c). The prediction initialization
times are selected according to the cable tension information from our simulator.
For each prediction, we compute the position RMSE separately
for the quadrotor and payload by comparing their predicted positions with the corresponding subsequent
odometry from the simulator over the
$1.55\,\mathrm{s}$ prediction horizon. 

\begin{figure*}[t]
    \centering
    \includegraphics[width=0.9\textwidth]
    {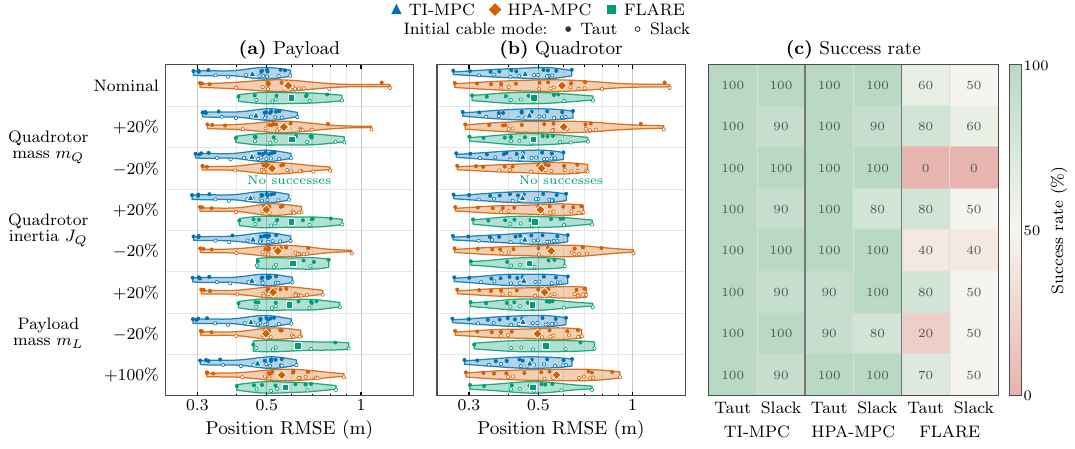}
    \caption{Position regulation under nominal parameters
    and plant--model mismatch.
    \textbf{(a,b)} Payload and quadrotor position RMSE
    distributions over each controller's successful
    trials on a logarithmic scale.
    Solid and open circles denote initially
    taut and slack configurations, respectively.
    Larger triangles, diamonds, and squares indicate
    means for \textbf{TI-MPC}, HPA-MPC, and FLARE.
    \textbf{(c)} Spatial success rate, evaluated using \eqref{eq:success_criterion}.}
    \label{fig:regulation_rmse_violin}
     \vspace{-15pt}
\end{figure*}

In Fig.~\ref{fig:timpc_hpc_predictions}(a),
\textbf{TI-MPC} predicts future cable-mode transitions
while driving the payload toward the origin, whereas
HPA-MPC retains the initially detected taut mode.
In Fig.~\ref{fig:timpc_hpc_predictions}(b), the prediction
starts in slack mode. \textbf{TI-MPC} anticipates cable
engagement and the resulting change in coupled
quadrotor--payload motion.
HPA-MPC instead propagates the payload descent under
slack-mode dynamics throughout the horizon, causing the
predicted separation to exceed its cable-model limit,
as indicated by the highlighted cable-length violation.
In Fig.~\ref{fig:timpc_hpc_predictions}(c), both predictions
start in taut mode. \textbf{TI-MPC} maintains closer
agreement with the subsequent measured trajectories
and achieves lower position prediction RMSE for both
the quadrotor and payload.

\textbf{TI-MPC} achieves lower position prediction RMSE for both
the quadrotor and payload across all three
phases. For predictions initialized near the taut-to-slack
transition in Fig.~\ref{fig:timpc_hpc_predictions}a,
the payload prediction RMSE is $0.107\,\mathrm{m}$ for
\textbf{TI-MPC} and $0.213\,\mathrm{m}$ for HPA-MPC. The corresponding
quadrotor prediction RMSE values are $0.100\,\mathrm{m}$
and $0.314\,\mathrm{m}$, respectively.
The largest difference in payload prediction accuracy
occurs when the prediction is initialized in slack mode,
as shown in Fig.~\ref{fig:timpc_hpc_predictions}b.
\textbf{TI-MPC} achieves a payload prediction RMSE of
$0.042\,\mathrm{m}$, compared with $5.607\,\mathrm{m}$
for HPA-MPC, corresponding to a $99.3\%$ reduction.
The corresponding quadrotor prediction RMSE values are
$0.065\,\mathrm{m}$ and $0.203\,\mathrm{m}$, respectively.
For predictions initialized in taut mode in
Fig.~\ref{fig:timpc_hpc_predictions}c, \textbf{TI-MPC} retains
lower prediction errors. Its payload and quadrotor
prediction RMSE values are $0.043\,\mathrm{m}$ and
$0.037\,\mathrm{m}$, respectively, compared with
$0.204\,\mathrm{m}$ and $0.449\,\mathrm{m}$ for HPA-MPC.

\subsubsection{Robustness to Parameter Uncertainty}
\label{sec:robustness_to_parameter_uncertainty}
In the third experiment, we evaluate robustness to
plant--model mismatch by independently varying the simulated
quadrotor mass, payload mass, and quadrotor inertia matrix
by $\pm20\%$ relative to their nominal values in Table~\ref{tab:simulation_parameters}. We additionally
consider a $100\%$ increase in payload mass. \textbf{TI-MPC} and
HPA-MPC retain their nominal model parameters and controller
settings, while the trained FLARE policy remains fixed.
Including the nominal case, we evaluate eight plant
conditions using the same $20$ initial configurations
for all three controllers, comprising $10$ initially taut
and $10$ initially slack configurations.

Initial quadrotor positions are sampled uniformly
within the box defined by the lower and upper bounds
$\begin{bmatrix}
    -2 & -2 & -2
\end{bmatrix}^{\top}\,\mathrm{m}$
and
$\begin{bmatrix}
    2 & 2 & 2
\end{bmatrix}^{\top}\,\mathrm{m}$,
respectively. Roll and pitch are sampled independently
and uniformly between the component-wise bounds
$\begin{bmatrix}
    -30^\circ & -30^\circ
\end{bmatrix}$
and
$\begin{bmatrix}
    30^\circ & 30^\circ
\end{bmatrix}$,
while yaw is fixed at zero. Payload positions are generated
relative to the cable attachment point. The attachment-to-payload
direction is sampled uniformly within a
cone of half-angle $60^\circ$.
The attachment-to-payload distance is set to $\cablelength$
for taut configurations and sampled uniformly from
$[0.4\cablelength,0.85\cablelength]$ for slack configurations.

Regulation accuracy is quantified using the quadrotor
and payload position RMSE.
A trial is classified as successful if the payload
position satisfies the following bounds:
\begin{equation}
\label{eq:success_criterion}
\begin{aligned}
\inf\vecp_{L}^d-\mathbf{b}
\leq \vecp_{L}(t)
\leq
\sup\vecp_{L}^d+\mathbf{b},
\end{aligned}
\end{equation}
where $\vecp_{L}^d$ denotes the desired position of the payload, and $\mathbf{b}=[3,3,3]^{\top}\,\mathrm{m}$ specifies the upper and lower bounds of the admissible operating region.
For this position regulation experiment, these bounds are centered at the desired payload position.

Fig.~\ref{fig:regulation_rmse_violin}a and Fig.~\ref{fig:regulation_rmse_violin}b show
the payload and quadrotor position RMSE distributions,
respectively, over each controller's successful trials.
Fig.~\ref{fig:regulation_rmse_violin}c reports success
rates for initially taut and slack configurations. Table~\ref{tab:payload_parameter_mismatch}
in Appendix~\ref{app:simulation_regulation_mismatch} provides the means,
standard deviations, failure counts, and mean execution
times.
Under nominal parameters, the first row of
Table~\ref{tab:payload_parameter_mismatch} shows that
\textbf{TI-MPC} achieves the lowest mean position RMSE for both
the quadrotor and payload. Its mean payload position
RMSE is $0.450\,\mathrm{m}$, compared with
$0.585\,\mathrm{m}$ for HPA-MPC and $0.599\,\mathrm{m}$
for FLARE, corresponding to reductions of $23.1\%$
and $24.9\%$, respectively.
The nominal row of Fig.~\ref{fig:regulation_rmse_violin}c
shows $100\%$ success for both \textbf{TI-MPC} and HPA-MPC controllers from
both initial cable modes. FLARE achieves $60\%$ success
from taut configurations and $50\%$ from slack
configurations.

Across all eight plant conditions,
Table~\ref{tab:payload_parameter_mismatch} reports the
lowest mean payload and quadrotor position RMSE for
\textbf{TI-MPC}, consistent with the mean markers in
Fig.~\ref{fig:regulation_rmse_violin}a and Fig.~\ref{fig:regulation_rmse_violin}b.
\textbf{TI-MPC}'s mean payload position RMSE ranges from
$0.444$ to $0.467\,\mathrm{m}$, while its mean quadrotor
position RMSE ranges from $0.445$ to $0.469\,\mathrm{m}$.
The standard deviations in Table~\ref{tab:payload_parameter_mismatch} are also
smaller than those of HPA-MPC for both metrics in every
condition. Thus, among successful trials, \textbf{TI-MPC} maintains
lower mean regulation errors and lower variability.

FLARE has the lowest success rate in every plant
condition. In particular, the $-20\%$ quadrotor-mass
row shows no successful FLARE trials from either
initial cable mode, explaining the absence of its
RMSE distributions in Fig.~\ref{fig:regulation_rmse_violin}a and Fig.~\ref{fig:regulation_rmse_violin}b.
For the doubled-payload mass condition, the final row of
Table~\ref{tab:payload_parameter_mismatch} reports a
mean payload position RMSE of $0.467\,\mathrm{m}$
for \textbf{TI-MPC}, compared with $0.558\,\mathrm{m}$ for
HPA-MPC and $0.573\,\mathrm{m}$ for FLARE.
These values correspond to reductions of $16.3\%$
and $18.5\%$, respectively.
However, the corresponding row of
Fig.~\ref{fig:regulation_rmse_violin}c shows that
\textbf{TI-MPC} succeeds in $19$ of $20$ trials, whereas
HPA-MPC succeeds in all $20$ trials.

The execution times in
Table~\ref{tab:payload_parameter_mismatch} show that
\textbf{TI-MPC} requires less solver computation time than
HPA-MPC in every condition.
Its mean execution time ranges from $1.996$ to
$2.177\,\mathrm{ms}$, compared with
$3.292$--$3.366\,\mathrm{ms}$ for HPA-MPC.
Comparing the solver times within each table row gives
reductions of $34.4\%$--$39.8\%$ with respect to HPA-MPC.
FLARE has the lowest reported computation times,
with mean policy-inference times of
$0.039$--$0.052\,\mathrm{ms}$, but it achieves the lowest success rates among the three
controllers in every evaluated condition, as shown in
Fig.~\ref{fig:regulation_rmse_violin}c.
\begin{figure*}[h]
    \centering
    \includegraphics[width=0.9\textwidth]
    {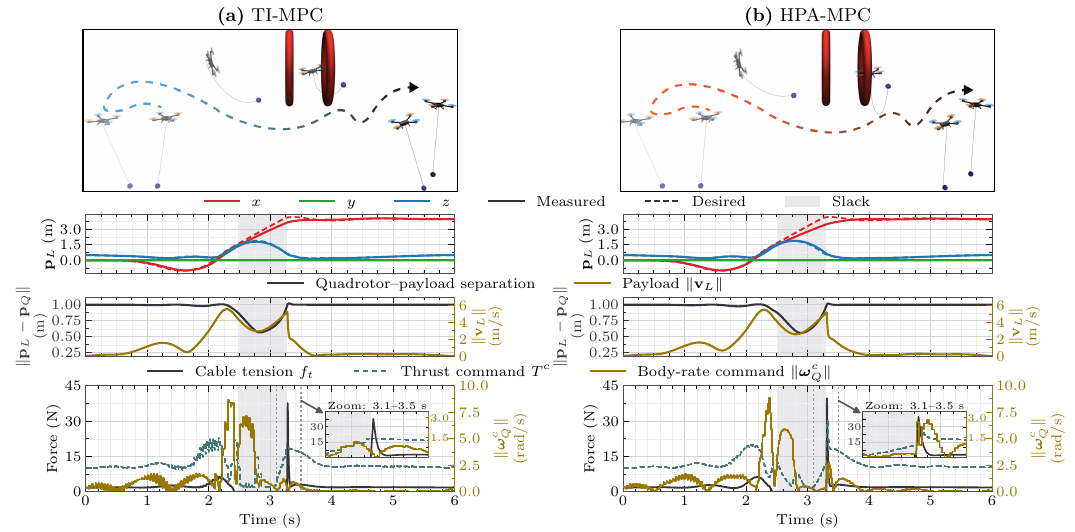}
    \caption{Trajectory tracking of the \emph{Fast} reference
in simulation under nominal parameters using
(a) \textbf{TI-MPC} and (b) HPA-MPC.
From top to bottom: quadrotor--payload motion;
measured (solid) and desired (dashed) payload position
components; quadrotor--payload separation and payload
speed; and cable tension, collective-thrust command,
and body-rate command norm. The slack interval shaded in gray is identified from
the measured cable tension.}
    \label{fig:timpc_hpampc_tracking_simulation}
     \vspace{-15pt}
\end{figure*}
\subsection{Trajectory Tracking with Slack--Taut Transitions}
\label{sec:trajectory_tracking_with_slack_taut_transitions_simulation}
In the fourth experiment, we evaluate \textbf{TI-MPC}
and HPA-MPC in tracking quadrotor--payload trajectories
containing slack--taut transitions. Both controllers
track the \emph{Slow} and \emph{Fast} references described
in Section~\ref{sec:trajectory_generation}, with maximum
desired payload velocities of $4.41\,\mathrm{m/s}$ and
$5.74\,\mathrm{m/s}$, respectively. Each reference lasts $6\,\mathrm{s}$ and starts from
a taut configuration, with the quadrotor and payload
initially located at $[0,0,1.5]^{\top}\,\mathrm{m}$
and $[0,0,0.5]^{\top}\,\mathrm{m}$, respectively.
The quadrotor is initialized with the identity attitude
quaternion and zero angular velocity. 

We consider the same plant conditions defined in
Section~\ref{sec:robustness_to_parameter_uncertainty}:
nominal parameters, plant-model $\pm20\%$ variations
in quadrotor mass, payload mass, and quadrotor inertia. \textbf{TI-MPC} and HPA-MPC tuning parameters remain unchanged across the experiment. Each reference trajectory
and plant condition is evaluated over $20$ trials per
controller from the same initial configuration.
Tracking accuracy is quantified using the quadrotor
and payload position RMSE relative to their respective references.

\begin{figure}[h]
    \centering
    \includegraphics[width=0.9\columnwidth]
    {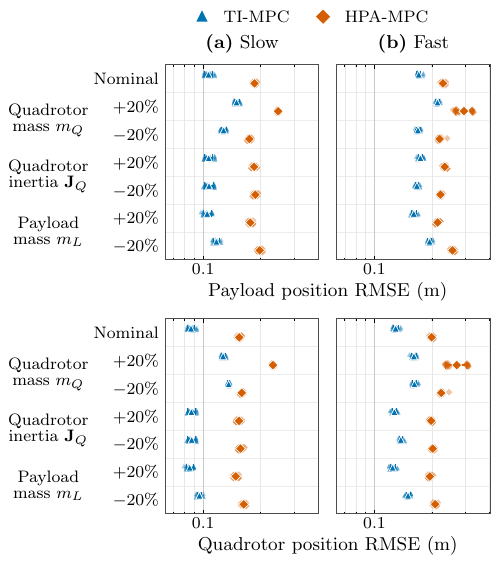}
    \caption{Trajectory-tracking accuracy under nominal
    parameters and plant-model mismatch. Columns (a) and (b) correspond to the
    \emph{Slow} and \emph{Fast} references, respectively.
    Large markers indicate means, horizontal error bars show the
    standard deviation, and faint markers represent
    individual trials.}
\label{fig:timpc_hpampc_trajecotry_simulation_metrics}
 \vspace{-15pt}
\end{figure}

%
Under nominal conditions, \textbf{TI-MPC} achieves a
payload position RMSE of $0.107\pm0.005\,\mathrm{m}$
for the \emph{Slow} reference, compared with
$0.186\pm0.003\,\mathrm{m}$ for HPA-MPC.
For the \emph{Fast} reference, the corresponding values
are $0.171\pm0.004\,\mathrm{m}$ and
$0.228\pm0.005\,\mathrm{m}$.
These results correspond to reductions in mean payload
position RMSE of $42.5\%$ and $25.0\%$, respectively. More details are provided in Table~\ref{tab:csv_tracking_mismatch} in
Appendix~\ref{app:simulation_tracking_mismatch}.

Across all seven plant conditions displayed in
Fig.~\ref{fig:timpc_hpampc_trajecotry_simulation_metrics},
\textbf{TI-MPC} achieves lower mean payload and quadrotor
position RMSE than HPA-MPC for both references.
The largest mean payload tracking errors for both
controllers occur when the quadrotor mass is increased
by $20\%$. Under this perturbation on the \emph{Fast}
reference, the payload position RMSE is
$0.214\pm0.005\,\mathrm{m}$ for \textbf{TI-MPC},
compared with $0.294\pm0.030\,\mathrm{m}$ for HPA-MPC.
Thus, \textbf{TI-MPC} achieves a $27.2\%$ lower mean
payload position RMSE and a smaller sample standard
deviation, indicating more consistent payload tracking
across trials in this condition.

Fig.~\ref{fig:timpc_hpampc_tracking_simulation} illustrates
tracking of the \emph{Fast} reference under nominal
conditions. During the highlighted slack interval, the
quadrotor--payload separation decreases to approximately
$0.6\,\mathrm{m}$ before returning to approximately
$1.0\,\mathrm{m}$ near $t=3.3\,\mathrm{s}$.
The largest visible position-tracking
difference appears in the payload $x$-component:
\textbf{TI-MPC} tracks the reference more closely than
HPA-MPC during slack motion and subsequent cable engagement.
The enlarged view in
Fig.~\ref{fig:timpc_hpampc_tracking_simulation}
also shows differences in the control commands near
cable engagement. Although both controllers experience
a cable-tension peak, HPA-MPC produces a sharper
thrust-command peak and a larger body-rate command norm.
\textbf{TI-MPC} adjusts the thrust command more gradually
and exhibits smaller command transients around the
transition while tracking the payload reference more
closely. This response is consistent with its prediction
model accounting for future cable engagement and the
resulting quadrotor--payload coupling during
optimization.

\section{Real-World Experiments}
\label{sec:real_world_experiments}
In this section, we compare \textbf{TI-MPC} with
HPA-MPC in hardware experiments to address the
following research questions:
\begin{enumerate}
    \item How do \textbf{TI-MPC} and HPA-MPC compare in payload
    position regulation accuracy, settling time, and their
    ability to accommodate slack--taut transitions from
    an initially taut configuration?

    \item How do \textbf{TI-MPC} and HPA-MPC compare in
    trajectory-tracking accuracy during maneuvers involving
    slack--taut transitions?

    \item Can \textbf{TI-MPC} maintain trajectory tracking
    through slack--taut transitions with payload masses
    up to $0.415\,\mathrm{kg}$?
\end{enumerate}

In the hardware experiments, \textbf{TI-MPC} and HPA-MPC
use the same solver settings and cost weights as in
Section~\ref{sec:Simulation_experiments}, summarized in
Tables~\ref{tab:controller_settings}
and~\ref{tab:controller_weights}, respectively.
 Model parameters remain fixed except for the payload mass, which is updated to match each load in Section~\ref{sec:trajectory_tracking_with_slack_taut_transitions_different_mass_real}. 
We exclude FLARE from the hardware comparisons because
the evaluated policy exhibited poor regulation performance
in the simulation experiments reported in
Section~\ref{sec:Simulation_experiments}.

The nominal payload mass is $0.20\,\mathrm{kg}$,
matching the simulation setup.
This is twice the payload mass used in the hardware
experiments of HPA-MPC~\cite{sarvaiya2025hpa}
($0.10\,\mathrm{kg}$) and exceeds those reported in
FLARE~\cite{Cao2026} ($0.070\,\mathrm{kg}$) and
IMPACTOR~\cite{wang2024impactor} ($0.054\,\mathrm{kg}$).
This setup allows us to evaluate \textbf{TI-MPC}'s
regulation and trajectory-tracking performance through
slack--taut transitions with a heavier suspended
payload than those used in these prior hardware
experiments.
 \vspace{-12pt}
\subsection{Position Regulation}
\label{sec:position_regulation_real}
The first set of hardware experiments evaluates payload
position regulation over $5$ trials per controller. The quadrotor and payload are
initially located at $[-0.5,-0.5,1.5]^{\top}\,\mathrm{m}$
and $[-0.5,-0.5,0.5]^{\top}\,\mathrm{m}$, respectively.
Their desired positions are
$[0.5,0.5,2.5]^{\top}\,\mathrm{m}$ and
$[0.5,0.5,1.5]^{\top}\,\mathrm{m}$, respectively.
No time-varying reference trajectory or cable-mode
sequence is prescribed. These experiments evaluate
the controllers' transient regulation performance
and their ability to generate slack--taut
transitions while driving the payload to its
desired position.

For both the quadrotor and payload, settling time is defined
as the first time the position-error norm enters  and remains within $0.10\,\mathrm{m}$
for at least $0.50\,\mathrm{s}$.

\begin{figure}[h]
    \centering
\includegraphics[width=0.95\columnwidth]{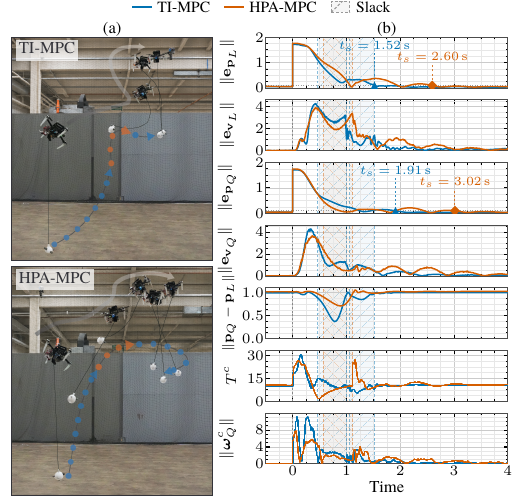}
    \caption{Real-world position regulation experiments using
\textbf{TI-MPC} and HPA-MPC.
(a) Photographic sequences of the regulation maneuvers.
(b) Payload and quadrotor position and velocity error
norms, quadrotor--payload separation, collective-thrust
command, and body-rate command norm.
Markers indicate the payload and quadrotor settling times.}
\label{fig:timpc_hpampc_regulation_real}
 \vspace{-12pt}
\end{figure}

Fig.~\ref{fig:timpc_hpampc_regulation_real} presents
the experimental maneuvers and the corresponding
control error metrics. As we can see, both controllers generate slack motion during the approach to the desired position, replicating the results previously obtained in Section \ref{sec:nominal_conditions}.
The quadrotor--payload separation decreases from
approximately $1.0\,\mathrm{m}$ to $0.4\,\mathrm{m}$
with \textbf{TI-MPC} and $0.7\,\mathrm{m}$ with HPA-MPC.

In Fig.~\ref{fig:timpc_hpampc_regulation_real}b,
the payload settling time is $1.52\,\mathrm{s}$ for
\textbf{TI-MPC} and $2.60\,\mathrm{s}$ for HPA-MPC.
The corresponding quadrotor settling times are
$1.91\,\mathrm{s}$ and $3.02\,\mathrm{s}$.
These results demonstrate that \textbf{TI-MPC} can account
for slack--taut transitions within the control optimization
while achieving shorter settling times in real-world experiments.
\textbf{TI-MPC} produces higher quadrotor speeds and
larger body-rate command magnitudes during the initial
transient, consistent with the shorter payload and
quadrotor settling times observed relative to HPA-MPC.
During subsequent cable engagement, however, HPA-MPC
exhibits a pronounced thrust-command peak and a larger
body-rate command norm, whereas \textbf{TI-MPC}
accommodates the transition with smaller command transients.

\begin{table}[t]
\caption{Real-World Position Regulation Performance}
\label{tab:real_payload_step_response}
\centering
\renewcommand{\arraystretch}{1.12}
\setlength{\tabcolsep}{3pt}
\small
\begin{tabularx}{\columnwidth}{@{}>{\raggedright\arraybackslash}X c c@{}}
\toprule
\textbf{Metric} & \textbf{TI-MPC} & \textbf{HPA-MPC}\\
\midrule
Payload position RMSE ($\mathrm{m}$)
& \textcolor{blue}{0.382 $\pm$ 0.005} & 0.405 $\pm$ 0.007\\
Quadrotor position RMSE ($\mathrm{m}$)
& 0.337 $\pm$ 0.001 & \textcolor{blue}{0.331 $\pm$ 0.004}\\
Payload settling time ($\mathrm{s}$)
& \textcolor{blue}{1.83 $\pm$ 0.24} & 2.51 $\pm$ 0.07\\
Quadrotor settling time ($\mathrm{s}$)
& \textcolor{blue}{1.87 $\pm$ 0.04} & 2.92 $\pm$ 0.07\\
Mean computation time ($\mathrm{ms}$)
& \textcolor{blue}{1.264 $\pm$ 0.044} & 3.565 $\pm$ 0.709\\
\bottomrule
\end{tabularx}
\par\smallskip
\parbox{\columnwidth}{\footnotesize
RMSE is reported as mean $\pm$ standard deviation across complete trials. \textcolor{blue}{Blue} denotes the lowest reported value in each row.
}
 \vspace{-12pt}
\end{table}

Table~\ref{tab:real_payload_step_response} summarizes
performance across the experiments.
\textbf{TI-MPC} achieves a mean payload position RMSE
of $0.382\,\mathrm{m}$, compared with
$0.405\,\mathrm{m}$ for HPA-MPC, a reduction of $5.7\%$.
The improvement is more pronounced in settling time:
the mean payload settling time decreases from
$2.51\,\mathrm{s}$ to $1.83\,\mathrm{s}$, while the
mean quadrotor settling time decreases from
$2.92\,\mathrm{s}$ to $1.87\,\mathrm{s}$.
These correspond to reductions of $27.1\%$ and
$36.0\%$, respectively. HPA-MPC achieves a slightly lower mean quadrotor position
RMSE, $0.331\,\mathrm{m}$ compared with $0.337\,\mathrm{m}$
for \textbf{TI-MPC}, despite its longer settling time.
This difference may be related to HPA-MPC's mode-dependent
cost formulation, which includes only quadrotor tracking
errors in the slack mode.
As reported in Table~\ref{tab:real_payload_step_response},
\textbf{TI-MPC} requires a mean solver execution time of $1.264\,\mathrm{ms}$, compared with
$3.565\,\mathrm{ms}$ for HPA-MPC, corresponding to a
$64.5\%$ reduction.
HPA-MPC failed in one of the five real-world payload position-regulation trials, whereas \textbf{TI-MPC} completed all five trials without failure. 

\begin{figure*}[h]
    \centering
\includegraphics[width=0.9\textwidth]{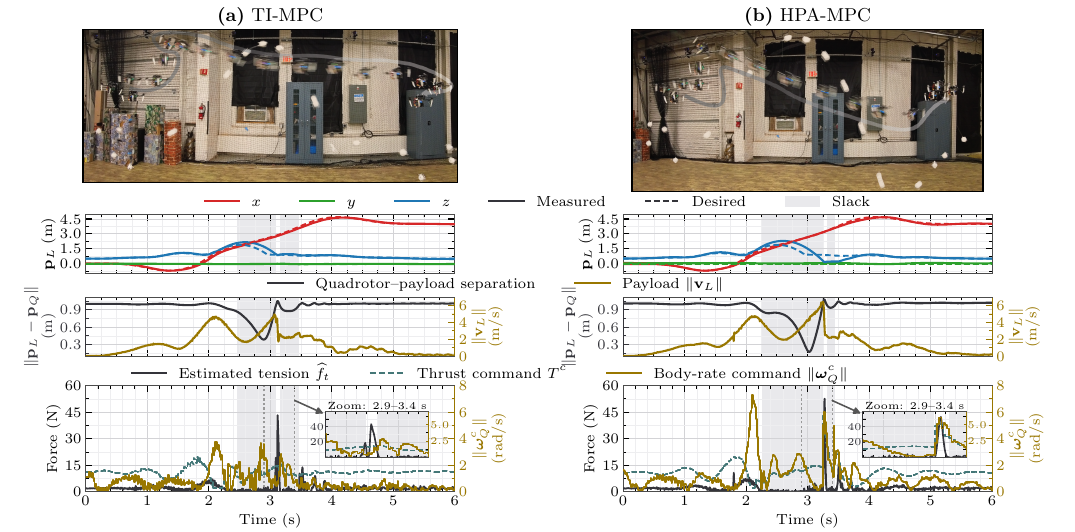}
    \caption{Real-world trajectory tracking of the \emph{Slow}
reference under nominal conditions using
(a) \textbf{TI-MPC} and (b) HPA-MPC.
Top: photographic sequences of the quadrotor--payload
motion during the experiments.
Second row: measured (solid) and desired (dashed)
payload position components.
Third row: quadrotor--payload separation and payload speed.
Bottom: estimated cable tension, collective-thrust command,
and body-rate command norm.
Gray shading indicates slack intervals identified from
the measured quadrotor--payload separation.}
\label{fig:timpc_hpampc_trajecotory_real}
    \vspace{-15pt}
\end{figure*}
 \vspace{-13pt}
\subsection{Trajectory Tracking with Slack--Taut Transitions}
\label{sec:trajectory_tracking_with_slack_taut_transitions_real}

In this real-world experiment, we evaluate the trajectory-tracking
performance of \textbf{TI-MPC} and HPA-MPC through
slack--taut transitions over five trials per controller for each reference.
Both controllers track the \emph{Slow} and \emph{Fast}
references described in Section~\ref{sec:trajectory_generation},
with maximum desired payload speeds of $4.41\,\mathrm{m/s}$
and $5.74\,\mathrm{m/s}$, respectively.
The quadrotor and payload are initially located at
$[0,0,1.5]^{\top}\,\mathrm{m}$ and
$[0,0,0.5]^{\top}\,\mathrm{m}$, respectively.
Tracking accuracy is quantified using the quadrotor
and payload position RMSEs relative to their respective
reference trajectories.
\begin{table*}[t]
\centering
\caption{Real-World Trajectory Tracking Performance.}
\label{tab:hardware_csv_tracking}
\renewcommand{\arraystretch}{1.3}
\setlength{\tabcolsep}{2pt}
\fontsize{8}{10}\selectfont
\begin{tabularx}{\textwidth}{@{}>{\raggedright\arraybackslash}p{0.21\textwidth} *{8}{>{\centering\arraybackslash}X}@{}}
\toprule
\textbf{Reference} & \multicolumn{2}{c}{\shortstack{\textbf{Payload position}\\\textbf{RMSE [m]}}} & \multicolumn{2}{c}{\shortstack{\textbf{Quadrotor position}\\\textbf{RMSE [m]}}} & \multicolumn{2}{c}{\textbf{Failures}} & \multicolumn{2}{c}{\shortstack{\textbf{Mean execution}\\\textbf{time [ms]}}}\\
\cmidrule(lr){2-3}\cmidrule(lr){4-5}\cmidrule(lr){6-7}\cmidrule(lr){8-9}
 & TI-MPC & HPA-MPC & TI-MPC & HPA-MPC & TI-MPC & HPA-MPC & TI-MPC & HPA-MPC\\
\midrule
\textbf{Slow}: $v_{L,\max}^{d}=4.41$ m/s & \textcolor{blue}{$0.181 \pm 0.010$} & $0.297 \pm 0.035$ & \textcolor{blue}{$0.115 \pm 0.005$} & $0.344 \pm 0.101$ & \textcolor{blue}{0/5} & 2/5 & \textcolor{blue}{$1.523$} & $3.004$\\
\midrule
\textbf{Fast}: $v_{L,\max}^{d}=5.74$ m/s & $0.284 \pm 0.021$ & \textemdash{} & $0.120 \pm 0.008$ & \textemdash{} & \textcolor{blue}{0/5} & \textcolor{red}{5/5} & \textcolor{blue}{$1.687$} & \textemdash{}\\
\bottomrule
\end{tabularx}
\par\smallskip
\parbox{\textwidth}{\footnotesize
RMSE is reported as mean $\pm$ standard deviation across complete trials. Mean execution times use the same trials and refer to the solver execution. \textemdash{} indicates that no eligible measurements were available. \textcolor{blue}{Blue} marks the lowest reported mean or failure count.  \textcolor{red}{Red} indicates failure in all five trials.
}
 \vspace{-15pt}
\end{table*}
Table~\ref{tab:hardware_csv_tracking} summarizes the hardware
tracking results. For the \emph{Slow} reference,
\textbf{TI-MPC} completes all five trials, whereas HPA-MPC
completes three. Among the completed trials, \textbf{TI-MPC}
achieves a payload position RMSE of
$0.181\pm0.010\,\mathrm{m}$, compared with
$0.297\pm0.035\,\mathrm{m}$ for HPA-MPC, corresponding
to a $39.1\%$ reduction in the mean.
The corresponding quadrotor position RMSE decreases from
$0.344\pm0.101\,\mathrm{m}$ to
$0.115\pm0.005\,\mathrm{m}$, a reduction of $66.6\%$.

Fig.~\ref{fig:timpc_hpampc_trajecotory_real} shows hardware
tracking of the \emph{Slow} reference. Both maneuvers
include a slack phase followed by cable engagement near
$t=3.2\,\mathrm{s}$.
The largest visible position-tracking difference occurs
in the payload altitude during and after this transition.
HPA-MPC exhibits a pronounced downward deviation from
the altitude reference, followed by a recovery, whereas
\textbf{TI-MPC} tracks the reference more closely after
cable engagement.
The enlarged views also show differences in the control
commands. Although both controllers exhibit a peak in
the estimated cable tension, HPA-MPC produces a sharper
thrust-command peak and a larger body-rate command norm
near cable engagement. \textbf{TI-MPC} accommodates the
transition with smaller command transients. 

For the \emph{Fast} reference,
Table~\ref{tab:hardware_csv_tracking} reports successful
completion of all five \textbf{TI-MPC} trials.
The payload and quadrotor position RMSEs are
$0.284\pm0.021\,\mathrm{m}$ and
$0.120\pm0.008\,\mathrm{m}$, respectively.
Compared with the \emph{Slow} reference, the mean payload
tracking error increases, while the mean quadrotor
tracking error remains close to its previous value
of $0.115\,\mathrm{m}$.
HPA-MPC fails to complete the \emph{Fast} reference,
crashing in all five trials. Therefore, no tracking-error
statistics are reported for this controller. These results demonstrate
\textbf{TI-MPC}'s ability to maintain trajectory tracking
through slack--taut transitions for both references
without controller retuning.
Table~\ref{tab:hardware_csv_tracking} also shows a lower
computational cost for \textbf{TI-MPC}.
On the \emph{Slow} reference, its mean solver execution
time is $1.523\,\mathrm{ms}$, compared with
$3.004\,\mathrm{ms}$ for HPA-MPC, a reduction of $49.3\%$.
 \vspace{-10pt}
\subsection{Trajectory Tracking Through Slack--Taut
Transitions with Different Payload Masses}
\label{sec:trajectory_tracking_with_slack_taut_transitions_different_mass_real}
As reported in Table~\ref{tab:hardware_csv_tracking},
HPA-MPC completes three of five trials of the \emph{Slow}
reference and does not complete the \emph{Fast} reference
with the nominal $0.200\,\mathrm{kg}$ payload.
Given these results, we do not extend its hardware
evaluation to heavier payloads. Instead, the following
experiments assess \textbf{TI-MPC}'s trajectory-tracking
performance through slack--taut transitions as the
payload mass increases.
We evaluate \textbf{TI-MPC} with payload masses of
$0.200$, $0.345$, and $0.415\,\mathrm{kg}$ to assess
its trajectory-tracking performance through slack--taut
transitions as the suspended load increases.
The two heavier payloads represent increases of
$72.5\%$ and $107.5\%$ relative to the
$0.2\,\mathrm{kg}$ baseline.
For each configuration, the payload mass parameter
in the prediction model is updated to match the payload mass. The solver settings and
cost weights remain unchanged.

For each payload mass, \textbf{TI-MPC} tracks the
\emph{Slow} reference described in
Section~\ref{sec:trajectory_generation}, which contains
slack--taut transitions and has a peak desired payload
speed of $4.41\,\mathrm{m/s}$.
The quadrotor and payload are initially located at
$[0,0,1.5]^{\top}\,\mathrm{m}$ and
$[0,0,0.5]^{\top}\,\mathrm{m}$, respectively.
We conduct five trials each with the $0.200\,\mathrm{kg}$
and $0.345\,\mathrm{kg}$ payloads, and one trial with
the $0.415\,\mathrm{kg}$ payload.
Tracking accuracy is quantified using the quadrotor
and payload position RMSEs relative to their
respective reference trajectories.

As shown in Table~\ref{tab:timpc_slow_mass_tracking},
\textbf{TI-MPC} maintains comparable mean payload
tracking accuracy when the payload mass increases
by $72.5\%$, from $0.2$ to $0.345\,\mathrm{kg}$.
The payload position RMSE changes from
$0.181\pm0.01\,\mathrm{m}$ to
$0.178\pm0.024\,\mathrm{m}$, while the mean quadrotor
position RMSE increases from $0.115$ to
$0.126\,\mathrm{m}$.
The larger standard deviation of the payload RMSE
indicates greater trial-to-trial variability at the
higher mass.

\begin{table}[t]
\caption{Real-World TI-MPC Slow-Trajectory Tracking with Different Payload Masses.}
\label{tab:timpc_slow_mass_tracking}
\centering
\renewcommand{\arraystretch}{1.3}
\setlength{\tabcolsep}{2pt}
\fontsize{8}{10}\selectfont
\begin{tabularx}{\columnwidth}{@{}c c *{2}{>{\centering\arraybackslash}X} c@{}}
\toprule
\shortstack{\textbf{Payload mass}\\$m_L$ [g]} & \shortstack{\textbf{Trials}\\$n$} & \shortstack{\textbf{Payload}\\\textbf{position}\\\textbf{RMSE [m]}} & \shortstack{\textbf{Quadrotor}\\\textbf{position}\\\textbf{RMSE [m]}} & \shortstack{\textbf{Mean}\\\textbf{execution}\\\textbf{time [ms]}}\\
\midrule
200 & 5 & $0.181 \pm 0.010$ & $0.115 \pm 0.005$ & 1.523\\
345 & 5 & $0.178 \pm 0.024$ & $0.126 \pm 0.008$ & 1.570\\
415 & 1 & $0.279$ & $0.177$ & 1.710\\
\bottomrule
\end{tabularx}
\par\smallskip
\parbox{\columnwidth}{\footnotesize
RMSE is mean $\pm$ sample standard deviation across the experiments. Execution time is the mean solver duration over the same trials.
}
 \vspace{-15pt}
\end{table}

\begin{figure}[h]
    \centering
\includegraphics[width=0.9\columnwidth]{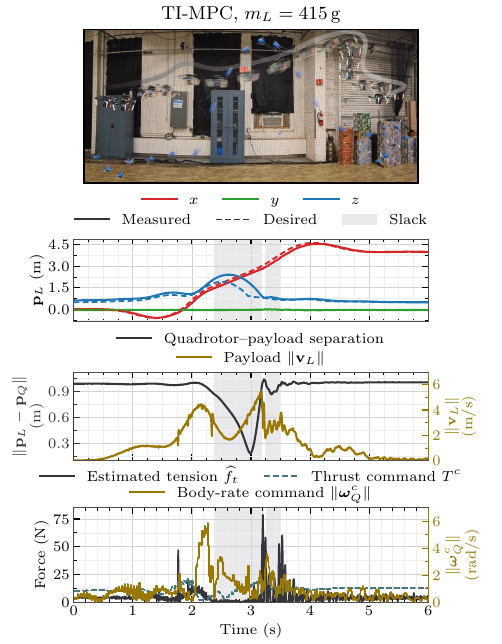}
    \caption{Hardware tracking of the \emph{Slow} reference
using \textbf{TI-MPC} with a $0.415\,\mathrm{kg}$ payload.
From top to bottom: quadrotor--payload motion;
measured (solid) and desired (dashed) payload position
components; quadrotor--payload separation and payload
speed; estimated cable tension, collective-thrust command,
and body-rate command norm.
Gray shading indicates slack intervals identified
from the measured separation.}
\label{fig:timpc_slow_415_real}
 \vspace{-10pt}
\end{figure}

With the $0.415\,\mathrm{kg}$ payload,
\textbf{TI-MPC} completes the trajectory through
slack--taut transitions, with payload and quadrotor
position RMSEs of $0.279\,\mathrm{m}$ and
$0.177\,\mathrm{m}$, respectively.
The payload RMSE in this trial is $54.1\%$ higher
than the mean obtained with the
$0.200\,\mathrm{kg}$ payload.
Fig.~\ref{fig:timpc_slow_415_real} shows the corresponding
tracking response. During the main slack interval,
the quadrotor--payload separation decreases to
approximately $0.2\,\mathrm{m}$ before returning to
approximately $1.0\,\mathrm{m}$ near
$t=3.2\,\mathrm{s}$.
The payload velocity reaches
$5.5\,\mathrm{m/s}$ shortly before cable engagement,
followed by a rapid reduction. 

Fig.~\ref{fig:timpc_slow_415_real} shows that the largest
tracking deviation occurs in the payload altitude,
which remains above the reference during slack motion.
Cable engagement near $t=3.2\,\mathrm{s}$ is accompanied
by an estimated cable-tension peak of approximately
$80\,\mathrm{N}$.
Following this transient, the vertical error decreases
and the payload slows as it approaches the final
reference position.
Despite the increased tracking errors reported in
Table~\ref{tab:timpc_slow_mass_tracking},
\textbf{TI-MPC} accommodates this transient cable load,
completes the maneuver with the $0.415\,\mathrm{kg}$
payload, and recovers tracking following the
slack--taut transition.

The $0.415\,\mathrm{kg}$ payload is $4.15$ times the
mass used in the hardware experiments of
HPA-MPC~\cite{sarvaiya2025hpa} and approximately
$5.9$ times that used in FLARE~\cite{Cao2026}.
With this payload, approaching half the quadrotor's
mass, \textbf{TI-MPC} completes a trajectory containing
slack--taut transitions and attains a measured peak
payload speed of approximately $5.5\,\mathrm{m/s}$.
To the best of our knowledge, this is the first
reported hardware demonstration of single-quadrotor
trajectory tracking through slack--taut transitions
combining a payload mass exceeding $0.4\,\mathrm{kg}$
with a payload speed above
$5\,\mathrm{m/s}$.
 \vspace{-10pt}

\section{Conclusions}
\label{sec:Conclusions}
This work presented \textbf{TI-MPC} for agile aerial
transportation through slack--taut transitions.
Relaxing the cable complementarity condition yields
a closed-form cable impulse and differentiable
discrete-time dynamics. Evaluating the cable impulse
from candidate states and control inputs allows
predicted cable-mode transitions to evolve during
optimization without a prescribed mode sequence.

Simulation results demonstrated improved prediction
accuracy relative to HPA-MPC, particularly when
anticipating cable engagement from a slack configuration.
Across $160$ position regulation trials per controller
under nominal parameters and plant--model mismatch,
\textbf{TI-MPC} achieved a spatial success rate of
$97.5\%$, compared with $95.6\%$ for HPA-MPC and
$48.8\%$ for the adapted FLARE policy.
For nominal trajectory tracking, \textbf{TI-MPC}
reduced mean payload position RMSE by $42.5\%$ and
$25.0\%$ relative to HPA-MPC on the \emph{Slow}
and \emph{Fast} references, respectively.

Hardware experiments demonstrated improvements in
both position regulation and trajectory tracking.
Relative to HPA-MPC, \textbf{TI-MPC} reduced mean
payload and quadrotor settling times by $27.1\%$
and $36.0\%$, respectively.
Furthermore, \textbf{TI-MPC} completed all five trials
of each reference, whereas HPA-MPC completed three
\emph{Slow} trials and none of the \emph{Fast} trials.
Among completed \emph{Slow} trials, \textbf{TI-MPC}
reduced mean payload position RMSE by $39.1\%$
relative to HPA-MPC.

Additional hardware experiments demonstrated agile
transportation through slack--taut transitions with
heavier payloads. \textbf{TI-MPC}
maintained comparable mean payload tracking accuracy
at $0.345\,\mathrm{kg}$. Although tracking errors
increased with a $0.415\,\mathrm{kg}$
payload, \textbf{TI-MPC} completed the maneuver,
with the payload reaching $5.5\,\mathrm{m/s}$ and
the estimated cable tension reaching approximately
$80\,\mathrm{N}$ during engagement.

Future work will investigate gradient-based policy
learning through differentiable physics using the
proposed cable model. We will also explore the
integration of \textbf{TI-MPC} as a trainable control
layer by differentiating the MPC solution with
respect to model and cost parameters.

\onecolumn
\appendices
\section{Simulation Position Regulation Performance under Plant--Model Mismatch}
\label{app:simulation_regulation_mismatch}

Table~\ref{tab:payload_parameter_mismatch} reports the detailed results of the simulation position  regulation experiment under plant-model mismatch.

\begin{table*}[!ht]
\centering
\caption{Simulation Position Regulation Performance under
Plant--Model Mismatch}
\label{tab:payload_parameter_mismatch}
\renewcommand{\arraystretch}{1.3}
\setlength{\tabcolsep}{2pt}
\fontsize{8}{10}\selectfont
\begin{tabularx}{\textwidth}{
@{}>{\raggedright\arraybackslash}X *{12}{c}@{}}
\toprule
&
\multicolumn{3}{c}{
    \shortstack{\textbf{Payload position}\\
    \textbf{RMSE [m]}}}
&
\multicolumn{3}{c}{
    \shortstack{\textbf{Quadrotor position}\\
    \textbf{RMSE [m]}}}
&
\multicolumn{3}{c}{\textbf{Failures}}
&
\multicolumn{3}{c}{
    \shortstack{\textbf{Mean execution}\\
    \textbf{time [ms]}}}
\\
\cmidrule(lr){2-4}
\cmidrule(lr){5-7}
\cmidrule(lr){8-10}
\cmidrule(lr){11-13}
\textbf{Plant condition}
& TI-MPC & HPA-MPC & FLARE
& TI-MPC & HPA-MPC & FLARE
& TI-MPC & HPA-MPC & FLARE
& TI-MPC & HPA-MPC & FLARE
\\
\midrule

Nominal parameters
& \textcolor{blue}{\shortstack{$0.450$\\$\pm 0.094$}}
& \shortstack{$0.585$\\$\pm 0.243$}
& \shortstack{$0.599$\\$\pm 0.146$}
& \textcolor{blue}{\shortstack{$0.453$\\$\pm 0.102$}}
& \shortstack{$0.595$\\$\pm 0.277$}
& \shortstack{$0.484$\\$\pm 0.129$}
& \textcolor{blue}{0/20}
& \textcolor{blue}{0/20}
& 9/20
& 2.056
& 3.298
& \textcolor{blue}{0.052}
\\
\midrule

$+20\%$ quadrotor mass, $\robotmass$
& \textcolor{blue}{\shortstack{$0.462$\\$\pm 0.093$}}
& \shortstack{$0.567$\\$\pm 0.173$}
& \shortstack{$0.603$\\$\pm 0.148$}
& \textcolor{blue}{\shortstack{$0.468$\\$\pm 0.105$}}
& \shortstack{$0.602$\\$\pm 0.246$}
& \shortstack{$0.482$\\$\pm 0.117$}
& \textcolor{blue}{1/20}
& \textcolor{blue}{1/20}
& 6/20
& 2.177
& 3.317
& \textcolor{blue}{0.046}
\\

$-20\%$ quadrotor mass, $\robotmass$
& \textcolor{blue}{\shortstack{$0.448$\\$\pm 0.090$}}
& \shortstack{$0.520$\\$\pm 0.126$}
& \textemdash
& \textcolor{blue}{\shortstack{$0.445$\\$\pm 0.095$}}
& \shortstack{$0.512$\\$\pm 0.135$}
& \textemdash
& \textcolor{blue}{0/20}
& \textcolor{blue}{0/20}
& 20/20
& \textcolor{blue}{2.008}
& 3.316
& \textemdash
\\
\midrule

$+20\%$ quadrotor inertia, $\robotinertia$
& \textcolor{blue}{\shortstack{$0.444$\\$\pm 0.092$}}
& \shortstack{$0.498$\\$\pm 0.103$}
& \shortstack{$0.599$\\$\pm 0.145$}
& \textcolor{blue}{\shortstack{$0.445$\\$\pm 0.100$}}
& \shortstack{$0.507$\\$\pm 0.135$}
& \shortstack{$0.488$\\$\pm 0.123$}
& \textcolor{blue}{1/20}
& 2/20
& 7/20
& 2.027
& 3.346
& \textcolor{blue}{0.045}
\\

$-20\%$ quadrotor inertia, $\robotinertia$
& \textcolor{blue}{\shortstack{$0.452$\\$\pm 0.089$}}
& \shortstack{$0.542$\\$\pm 0.147$}
& \shortstack{$0.604$\\$\pm 0.121$}
& \textcolor{blue}{\shortstack{$0.452$\\$\pm 0.102$}}
& \shortstack{$0.550$\\$\pm 0.182$}
& \shortstack{$0.468$\\$\pm 0.100$}
& \textcolor{blue}{0/20}
& \textcolor{blue}{0/20}
& 12/20
& 2.046
& 3.304
& \textcolor{blue}{0.047}
\\
\midrule

$+20\%$ payload mass, $\loadmass$
& \textcolor{blue}{\shortstack{$0.448$\\$\pm 0.094$}}
& \shortstack{$0.524$\\$\pm 0.122$}
& \shortstack{$0.590$\\$\pm 0.133$}
& \textcolor{blue}{\shortstack{$0.449$\\$\pm 0.104$}}
& \shortstack{$0.523$\\$\pm 0.144$}
& \shortstack{$0.479$\\$\pm 0.118$}
& \textcolor{blue}{1/20}
& \textcolor{blue}{1/20}
& 7/20
& 1.996
& 3.292
& \textcolor{blue}{0.039}
\\

$-20\%$ payload mass, $\loadmass$
& \textcolor{blue}{\shortstack{$0.445$\\$\pm 0.091$}}
& \shortstack{$0.497$\\$\pm 0.106$}
& \shortstack{$0.629$\\$\pm 0.184$}
& \textcolor{blue}{\shortstack{$0.446$\\$\pm 0.100$}}
& \shortstack{$0.497$\\$\pm 0.133$}
& \shortstack{$0.527$\\$\pm 0.159$}
& \textcolor{blue}{0/20}
& 3/20
& 13/20
& 2.069
& 3.366
& \textcolor{blue}{0.043}
\\

$+100\%$ payload mass, $\loadmass$
& \textcolor{blue}{\shortstack{$0.467$\\$\pm 0.094$}}
& \shortstack{$0.558$\\$\pm 0.144$}
& \shortstack{$0.573$\\$\pm 0.125$}
& \textcolor{blue}{\shortstack{$0.469$\\$\pm 0.105$}}
& \shortstack{$0.571$\\$\pm 0.181$}
& \shortstack{$0.481$\\$\pm 0.118$}
& 1/20
& \textcolor{blue}{0/20}
& 8/20
& 2.014
& 3.346
& \textcolor{blue}{0.049}
\\

\bottomrule
\end{tabularx}
\par\smallskip
\parbox{\textwidth}{\footnotesize
RMSE is reported as mean $\pm$ sample standard deviation
across each controller's successful trials.
A trial is classified as a failure if the payload
violates the spatial bounds in \eqref{eq:success_criterion}
at any time during the experiment.
Execution times are measured over the same successful
trials and refer to MPC solver execution or FLARE
policy inference.
\textemdash{} indicates that no successful trials
were available.
\textcolor{blue}{Blue} marks the lowest reported mean
or failure count.
}
\end{table*}
\section{Simulation Trajectory Tracking Performance under Plant--Model Mismatch}
\label{app:simulation_tracking_mismatch}

Table~\ref{tab:csv_tracking_mismatch} reports the detailed  results of the simulation trajectory tracking experiment under plant-model mismatch.

\begin{table*}[!ht]
\centering
\caption{Simulation Trajectory Tracking Performance under Plant-Model Mismatch.}
\label{tab:csv_tracking_mismatch}
\renewcommand{\arraystretch}{1.3}
\setlength{\tabcolsep}{2pt}
\fontsize{8}{10}\selectfont
\begin{tabularx}{\textwidth}{@{}>{\raggedright\arraybackslash}p{0.27\textwidth} *{6}{>{\centering\arraybackslash}X}@{}}
\toprule
\textbf{Plant condition} & \multicolumn{2}{c}{\textbf{Payload position RMSE [m]}} & \multicolumn{2}{c}{\textbf{Quadrotor position RMSE [m]}} & \multicolumn{2}{c}{\textbf{Mean execution time [ms]}}\\
\cmidrule(lr){2-3}\cmidrule(lr){4-5}\cmidrule(lr){6-7}
 & TI-MPC & HPA-MPC & TI-MPC & HPA-MPC & TI-MPC & HPA-MPC\\
\midrule
\multicolumn{7}{l}{\textbf{Slow}: $v_{L,\max}^{d}=4.41$ m/s}\\
Nominal parameters & \textcolor{blue}{$0.107 \pm 0.005$} & $0.186 \pm 0.003$ & \textcolor{blue}{$0.086 \pm 0.004$} & $0.154 \pm 0.003$ & \textcolor{blue}{2.160} & 3.167\\
$+20\%$ quadrotor mass, $m_Q$ & \textcolor{blue}{$0.149 \pm 0.005$} & $0.247 \pm 0.003$ & \textcolor{blue}{$0.127 \pm 0.003$} & $0.232 \pm 0.003$ & \textcolor{blue}{2.181} & 3.053\\
$-20\%$ quadrotor mass, $m_Q$ & \textcolor{blue}{$0.128 \pm 0.004$} & $0.174 \pm 0.003$ & \textcolor{blue}{$0.136 \pm 0.002$} & $0.159 \pm 0.002$ & \textcolor{blue}{1.876} & 2.845\\
$+20\%$ quadrotor inertia, $\mathbf{J}_Q$ & \textcolor{blue}{$0.107 \pm 0.005$} & $0.185 \pm 0.004$ & \textcolor{blue}{$0.087 \pm 0.004$} & $0.154 \pm 0.004$ & \textcolor{blue}{1.802} & 2.646\\
$-20\%$ quadrotor inertia, $\mathbf{J}_Q$ & \textcolor{blue}{$0.107 \pm 0.006$} & $0.187 \pm 0.004$ & \textcolor{blue}{$0.087 \pm 0.004$} & $0.157 \pm 0.004$ & \textcolor{blue}{1.669} & 2.446\\
$+20\%$ payload mass, $m_L$ & \textcolor{blue}{$0.105 \pm 0.005$} & $0.176 \pm 0.004$ & \textcolor{blue}{$0.085 \pm 0.003$} & $0.148 \pm 0.003$ & \textcolor{blue}{1.497} & 2.214\\
$-20\%$ payload mass, $m_L$ & \textcolor{blue}{$0.117 \pm 0.004$} & $0.198 \pm 0.004$ & \textcolor{blue}{$0.096 \pm 0.003$} & $0.163 \pm 0.003$ & \textcolor{blue}{1.295} & 1.963\\
\midrule
\multicolumn{7}{l}{\textbf{Fast}: $v_{L,\max}^{d}=5.74$ m/s}\\
Nominal parameters & \textcolor{blue}{$0.171 \pm 0.004$} & $0.228 \pm 0.005$ & \textcolor{blue}{$0.129 \pm 0.004$} & $0.199 \pm 0.004$ & \textcolor{blue}{1.062} & 1.729\\
$+20\%$ quadrotor mass, $m_Q$ & \textcolor{blue}{$0.214 \pm 0.005$} & $0.294 \pm 0.030$ & \textcolor{blue}{$0.161 \pm 0.005$} & $0.270 \pm 0.034$ & \textcolor{blue}{0.976} & 1.622\\
$-20\%$ quadrotor mass, $m_Q$ & \textcolor{blue}{$0.169 \pm 0.004$} & $0.219 \pm 0.006$ & \textcolor{blue}{$0.162 \pm 0.005$} & $0.224 \pm 0.006$ & \textcolor{blue}{0.993} & 1.569\\
$+20\%$ quadrotor inertia, $\mathbf{J}_Q$ & \textcolor{blue}{$0.174 \pm 0.005$} & $0.233 \pm 0.004$ & \textcolor{blue}{$0.127 \pm 0.004$} & $0.198 \pm 0.004$ & \textcolor{blue}{0.892} & 1.436\\
$-20\%$ quadrotor inertia, $\mathbf{J}_Q$ & \textcolor{blue}{$0.167 \pm 0.004$} & $0.222 \pm 0.003$ & \textcolor{blue}{$0.137 \pm 0.003$} & $0.202 \pm 0.003$ & \textcolor{blue}{0.857} & 1.407\\
$+20\%$ payload mass, $m_L$ & \textcolor{blue}{$0.161 \pm 0.005$} & $0.214 \pm 0.005$ & \textcolor{blue}{$0.125 \pm 0.004$} & $0.195 \pm 0.004$ & \textcolor{blue}{0.811} & 1.325\\
$-20\%$ payload mass, $m_L$ & \textcolor{blue}{$0.194 \pm 0.005$} & $0.256 \pm 0.005$ & \textcolor{blue}{$0.150 \pm 0.004$} & $0.208 \pm 0.004$ & \textcolor{blue}{0.809} & 1.320\\
\bottomrule
\end{tabularx}
\par\smallskip
\parbox{\textwidth}{\footnotesize
\textcolor{blue}{Blue} marks the lower mean within each comparison. $v_{L,\max}^{d}$ is the maximum desired payload velocity from the desired trajectory. RMSE columns show mean $\pm$ sample STD across repeated trials.
}
\end{table*}
\twocolumn

\bibliographystyle{IEEEtran}
\bibliography{references}
\end{document}